\documentclass[10pt,twocolumn,letterpaper]{article}

\usepackage{cvpr}              

\usepackage{amsmath,amssymb}
\usepackage{booktabs}
\usepackage{colortbl}   
\usepackage{multirow}
\usepackage{listings}   
\usepackage[T1,OT1]{fontenc}   
\usepackage[skins,breakable]{tcolorbox}
\usepackage{capt-of}
\definecolor{promptframe}{RGB}{22,44,64}
\definecolor{promptblue}{RGB}{74,144,226}
\definecolor{promptorange}{RGB}{237,125,49}
\newcommand{\promptfont}{\fontencoding{T1}\fontfamily{ComicNeue-TLF}\selectfont}
\newtcolorbox{promptbox}[1][]{enhanced,colback=white,colframe=promptframe,boxrule=1.2pt,arc=3mm,left=6pt,right=6pt,top=5pt,bottom=5pt,fontupper=\promptfont\small,segmentation style={promptblue,dashed,line width=0.5pt},#1}
\lstdefinestyle{prompt}{basicstyle=\promptfont\footnotesize,breaklines=true,columns=fullflexible,keepspaces=true,frame=none,aboveskip=3pt,belowskip=0pt,showstringspaces=false,literate={-}{{\char45}}1}

\definecolor{cvprblue}{rgb}{0.21,0.49,0.74}
\usepackage[pagebackref,breaklinks,colorlinks,allcolors=cvprblue]{hyperref}
\usepackage[capitalize,nameinlink]{cleveref}

\def\confName{CVPR}
\def\confYear{2027}

\newcommand{\method}{\textsc{MemLoop}}
\newcommand{\dgcg}{DGCG}

\usepackage{dsfont}

\newcommand{\kimiB}[1]{\textcolor{black}{#1}}

\title{\method: Agentic Long-Video Understanding with Active Multimodal Memory}

\author{Yifan Jiang$^{1}$\thanks{work done while as intern at Amazon}, Jayakrishnan Unnikrishnan$^{2}$, Rohit Gupta$^{2}$ \\
Zhimin Chen$^{2}$, Bhagyashree Puranik$^{2}$, Rui Zhao$^{2}$\thanks{Corresponding author} \\
$^1$USC, $^2$Amazon \\
{\tt\small yjiang44@usc.edu, \{jayunn, rohitgpt, zhiminch, bpuranik, zhaori\}@amazon.com} 
}

\begin{document}
\maketitle


\begin{abstract}
Long video understanding remains challenging, as models often fail to capture dispersed evidence and long-range temporal dependencies due to limited context. Existing works mitigate this with two kinds of agentic frameworks: text-retrieval frameworks convert the video into text in advance for the model to retrieve from, but can miss visual evidence, while frame-retrieval frameworks let the model call tools to sample frames during reasoning, but cover far less of the video within the same context.
To address this dilemma, we propose \textbf{\method}, an agentic framework that repeats a two-turn loop until ready to answer:~it samples question-relevant frames~(sampling turn) and records visual evidence in an active external multimodal memory~(memory turn). Only the memory persists across loops while the sampled frames are cleared, expanding video coverage with minimal context growth. To train this behavior, we build a data synthesis pipeline and construct \method-Traj-\kimiB{60K} for SFT cold start and \method-\kimiB{97K} for RL training. We further introduce Loop-Aligned GRPO~(LA-GRPO), which groups the loops of rollouts by loop index for finer credit assignment and rewards loops approaching the evidence. Experiments on four long-video benchmarks show that \method\ improves Qwen2.5-VL-7B and Qwen3-VL-8B by 12.0\% and 10.2\% on average, setting the state of the art among agentic models on each, and even surpasses models with 10\(\times\) more parameters. Further studies verify the design of LA-GRPO and the two-turn loop framework, and show that on long videos \method\ accesses more visual information than its context can hold.
\end{abstract}
\section{Introduction}
\label{sec:intro}

\begin{figure*}[t]
\centering
\includegraphics[width=0.95\textwidth]{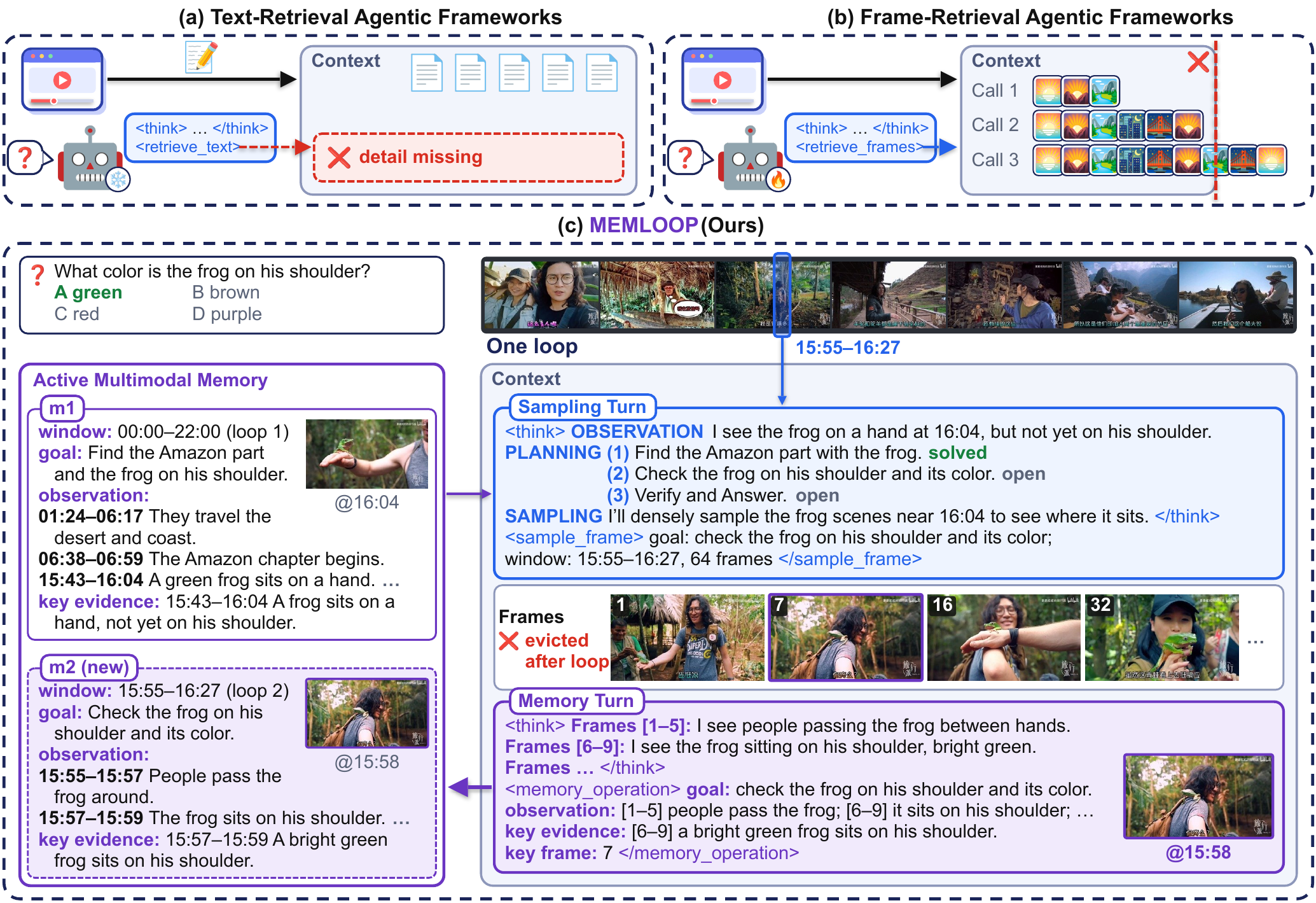}
\caption{Overview of three frameworks for long-video understanding: (a) text-retrieval agentic frameworks, (b) frame-retrieval agentic frameworks, and (c) \method.}
\label{fig:paradigms}
\vspace{-10pt}
\end{figure*}

%

Despite the rapid progress of Multimodal Large Language Models~(MLLMs)~\cite{bai2025qwen3vl,openai2026gpt54} in video understanding, long videos~\cite{wang2025lvbench,fu2025videomme,zhou2025mlvu,wu2024longvideobench} remain challenging, as MLLMs' limited context window struggles to encompass the scattered visual evidence and long-range temporal dependencies. To mitigate this, existing works adopt agentic frameworks that retrieve information on demand, but face a trade-off between visual detail and video coverage: \textit{Text-retrieval agentic frameworks}~(\cref{fig:paradigms}a) pre-process the video into textual representations~(e.g., captions), which serve as a database~(or a memory) for a model to retrieve from and reason over iteratively~\cite{wang2024videoagent,ren2026videorag,zhang2026deep,chen2026memdreamer}. While the text covers the entire video, it is generated without the question and may lose question-relevant visual details. \textit{Frame-retrieval agentic frameworks}~(\cref{fig:paradigms}b), instead, let an MLLM think with the video, interleaving reasoning with sampling tools to retrieve question-relevant frames~\cite{he2026framethinker,pan2026timesearch,zhang2025eva,zou2026videobrain}. However, every retrieved frame remains in the context, so the total number of frames is bounded by the context window.

To break this trade-off, we propose \textbf{\method}, an agentic framework that samples question-relevant frames and retains its visual observations in an active external multimodal memory~\cite{xia2026memory}, expanding video coverage with minimal context growth~(\cref{fig:paradigms}c). Specifically, \method\ reasons over a long video through an iterative two-turn loop, where after each loop the sampled frames are cleared and only the memory persists.  Within each loop, the model first reviews the memory, plans the next step, and samples frames from a chosen window~(sampling turn). After viewing the sampled frames, it then records its visual observations and the question-relevant evidence into the memory as a new entry~(memory turn). The loop ends when the model judges the memory sufficient, and it then re-examines the key evidence and gives the answer.

Following prior work, we adopt reinforcement fine-tuning~(RFT)~\cite{trung2024reft}, i.e., supervised fine-tuning~(SFT) followed by reinforcement learning~(RL), to support \method\ in learning this two-turn loop~\cite{guo2025deepseekr1,feng2025videor1,wang2025videorft,jiang2025videop2r,wan2026srpo}. In the \textbf{SFT stage}, we design the \textbf{Double-Gate Clue-Guidance (\dgcg)} pipeline, which synthesizes trajectories guided by the ground truth yet grounded in visible evidence: a proposer generates the initial trajectory, a critic with the ground truth suggests revisions, and a judge without the ground truth decides which revisions to keep. With \dgcg, we curate questions from \kimiB{22} public video QA datasets to produce \textbf{\method-Traj-\kimiB{60K}} for SFT warm-up and \textbf{\method-\kimiB{97K}} for further RL. In the \textbf{RL stage}, we propose \textbf{Loop-Aligned GRPO (LA-GRPO)}, which, rather than crediting all loops with a single final accuracy reward~\cite{shao2024grpo,jin2025searchr1,wei2025turncredit,yu2025memagent}, groups the loops of rollouts by loop index for finer credit assignment and further rewards the loops whose sampling windows move closer to the evidence than earlier loops.

We conduct comprehensive experiments on four widely used long-video benchmarks~\cite{wang2025lvbench,fu2025videomme,zhou2025mlvu,wu2024longvideobench}, comparing \method\ with representative agentic models (\eg, Video-o3~\cite{videoo3}). Results show that \method\ improves Qwen2.5-VL-7B and Qwen3-VL-8B by 12.0\% and 10.2\% on average, setting the state of the art among agentic models on each with matching visual tokens, and even surpassing models with 10\(\times\) more parameters. Further studies verify the design of LA-GRPO and the two-turn loop framework, show that the memory is information-sufficient for downstream reasoning, and reveal that on long videos \method\ accesses more visual information than its context can hold. Our key contributions are: (i) An agentic framework, \method, whose two-turn loop with an active external multimodal memory expands video coverage with minimal context growth. (ii) A data generation pipeline, \dgcg, that synthesizes trajectories guided by the ground truth yet grounded in visible evidence, yielding \method-Traj-\kimiB{60K} and \method-\kimiB{97K}. (iii) An RL algorithm, LA-GRPO, that groups loops by loop index for finer credit assignment and rewards loops moving closer to the evidence. (iv) Comprehensive evaluation showing state-of-the-art performance among agentic models, with further studies verifying our designs.

\section{Related Work}
\label{sec:related}

\noindent\textbf{Long-Video Understanding.} With the rapid progress of MLLMs~\cite{zhang2025llavavideovideoinstructiontuning,li2024llava,maaz2024video,gupta2026ville} in video understanding, recent attention has shifted to long videos, which carry far more frames than a context window can hold~\cite{qu2025does,wang2025lvbench,wu2024longvideobench}. One line of work fits more of the video into the model by extending the context~\cite{zhang2024longva,chen2024longvila} or compressing frame tokens~\cite{song2024moviechat} through SFT. Following the success of DeepSeek-R1~\cite{guo2025deepseekr1}, another line adopts RFT~\cite{trung2024reft} to strengthen the reasoning over the input frames~\cite{feng2025videor1,wang2025videorft,jiang2025videop2r} and often builds the RL stage on variants of GRPO~\cite{shao2024grpo}. However, both lines answer in a single pass over a fixed set of frames, which may miss the evidence in a long video. In contrast, \method\ is an agentic framework~\cite{abou2025agentic} that reasons through multi-turn tool calls and samples frames from the video on demand.

\noindent\textbf{Agentic Frameworks for Video Understanding.} Agentic frameworks retrieve information from the video on demand and can be broadly categorized into two kinds. Text-retrieval frameworks convert the video into text in advance for a model to retrieve from~\cite{zhang2024llovi,wang2024videoagent,ren2026videorag,zhang2026deep,chen2026memdreamer}. For example, VideoAgent~\cite{wang2024videoagent} uses an LLM to read frame captions and retrieve more when needed. Frame-retrieval frameworks let an MLLM call sampling tools to retrieve frames directly~\cite{xu2025viarl,zhang2025eva,zou2026videobrain,liu2026videotempo3,videoo3,yang2025longvt}. However, the text may lose question-relevant visual details, while the retrieved frames remain in the context and bound video coverage. In contrast, \method\ clears the sampled frames after each loop and carries only an active external multimodal memory, expanding video coverage with minimal context growth.

\section{\method\ Framework}
\label{sec:framework}
\definecolor{turnonebg}{HTML}{EEF4FF}\definecolor{turnoneline}{HTML}{2563EB}
\definecolor{turntwobg}{HTML}{F1EAFC}\definecolor{turntwoline}{HTML}{6A35C2}

In this section, we introduce the overall design of the \method\ framework~(\cref{fig:paradigms}c). Like prior video agentic models~\cite{videoo3,liu2026videotempo3}, \method\ interleaves reasoning with frame-sampling tool calls but with two key differences: reasoning and sampling are organized into an iterative two-turn loop, and an active external multimodal memory is carried across loops. We first formulate the \method\ trajectory from question to answer, then introduce its loop structure and memory mechanism, and finally the answering step. We provide implementation details in the appendix.

\subsection{Trajectory}
\label{sec:framework:formulation}

\setlength{\abovedisplayskip}{4pt plus 1pt minus 1pt}\setlength{\belowdisplayskip}{4pt plus 1pt minus 1pt}\setlength{\abovedisplayshortskip}{2pt plus 1pt}\setlength{\belowdisplayshortskip}{2pt plus 1pt}Given a video $V$ and question $q$, a \method\ trajectory goes from the question to the answer through at most $K_{\max}$ loops,
\begin{equation}
\tau = (q, \ell_1, \ell_2, \dots, \ell_K, y), \quad K \le K_{\max}.
\label{eq:trajectory}
\end{equation}
Each loop $\ell_k$ starts from the context
\begin{equation}
C_k = (q, O, M_{k-1}),
\label{eq:context}
\end{equation}
where $O$ is a fixed set of 32 overview frames spread evenly across the whole video at low resolution and shared by all loops, serving as a coarse map of the video, and $M_{k-1}$ is the memory accumulated over the previous loops~($M_0 = \emptyset$). Each loop except the last ends by writing one memory entry, which is appended to the memory carried across loops,
\begin{gather}
m_k = \ell_k(C_k), \label{eq:loop}\\
M_k = M_{k-1} \oplus m_k. \label{eq:memory}
\end{gather}
The trajectory ends when the last loop $\ell_K$ outputs the answer $y$ instead of a memory entry~(\cref{sec:framework:answer}).

\subsection{One Loop}
\label{sec:framework:loop}

Within each loop $k$, the model reasons in two turns with frame sampling in between,
\begin{align}
&(t^{(s)}_k, a_k) \sim \pi_\theta(\cdot \mid C_k), && \text{\small (sampling turn)} \label{eq:turn_s}\\
&F_k = \mathrm{Sample}(V, a_k), && \label{eq:sample}\\
&(t^{(m)}_k, m_k) \sim \pi_\theta(\cdot \mid C_k, t^{(s)}_k, a_k, F_k), && \text{\small (memory turn)} \label{eq:turn_m}
\end{align}
where in the sampling turn~(\cref{eq:turn_s}), the model $\pi_\theta$ with parameters $\theta$ reads the current context, including the memory, to plan and decide where to sample next in its thinking $t^{(s)}_k$, and triggers a sampling call $a_k$ on a specific time window. The tool then samples frames $F_k$ from that window. In the memory turn~(\cref{eq:turn_m}), the model makes visual observations of these frames~($t^{(m)}_k$) and records them as the memory entry $m_k$. We walk through each turn below with a real example of one loop~(\cref{fig:paradigms}c).

\noindent\textbf{Sampling Turn.} The model outputs in the following format:

{\centering\footnotesize\vspace{4pt}
\fcolorbox{turnoneline}{turnonebg}{\texttt{<think>}\textsc{Observation}, \textsc{Planning}, \textsc{Sampling}\texttt{</think>}}\\[3pt]
\fcolorbox{turnoneline}{turnonebg}{\texttt{<sample\_frame>}$a_k$\texttt{</sample\_frame>}}
\par\vspace{4pt}}
\noindent Within \texttt{<think>}, the model goes through three steps. (1)~\textsc{Observation} first examines the question, the overview frames and the memory, and then states what is needed to answer and what is still missing. (2)~\textsc{Planning} follows the observation and breaks the question into an ordered list of observable goals (\eg, ``\textit{Find the Amazon part with the frog}''), and marks each as open or solved. This list guides the model step by step from the current context to the answer. The plan is regenerated in each loop to better adapt to the evidence found in earlier loops. Notably, the list always ends with a ``\textit{Verify and Answer}'' goal, so that once the model judges every other goal solved, it triggers the answer turn~(\cref{sec:framework:answer}). (3)~\textsc{Sampling} selects the earliest open goal to pursue in this loop, locates where it likely lies from the memory and the overview frames, and picks a window to explore a new region or zoom into a sampled one. In the \texttt{<sample\_frame>} block, the model then summarizes its reasoning into the sampling call $a_k$ in JSON format, which names the window along with other metadata (\eg, the selected goal). The tool then returns the frames $F_k$~($|F_k| = 64$) spread evenly over the window. \\
In the example of \cref{fig:paradigms}c, the model analyzes the current memory and finds a frog on a hand at 16:04 but not yet on his shoulder, so it plans a new goal of checking the shoulder and samples 64 frames from 15:55 to 16:27 accordingly.

\noindent\textbf{Memory Turn.} The model observes the sampled frames and writes the memory entry, with its output in the following format:

{\centering\footnotesize\vspace{4pt}
\fcolorbox{turntwoline}{turntwobg}{\texttt{<think>}frame groups\texttt{</think>}}\\[3pt]
\fcolorbox{turntwoline}{turntwobg}{\texttt{<memory\_operation>}$m_k$\texttt{</memory\_operation>}}
\par\vspace{4pt}}
\noindent Within \texttt{<think>}, the model splits the frames into a few consecutive segments and describes each segment with a visual observation headed by its frame indices (\eg, ``\textit{Frames [1--5]: I see people passing the frog between hands.}''). In the \texttt{<memory\_operation>} block, the model then summarizes the progress of this loop into the memory entry $m_k$ in JSON format with four fields: (1)~the \textit{goal} pursued in the sampling turn, (2)~the \textit{observation} from \texttt{<think>}, (3)~the \textit{key evidence} relevant to the question, also headed by its frame indices, and (4)~one \textit{key frame} from this evidence as the most informative frame~(\eg, ``\textit{Frame [7]}'').

\noindent\textbf{Memory Update.} When the loop ends, two operations follow. First, the new memory entry is appended to the memory (\cref{eq:memory}, left of \cref{fig:paradigms}c), with its frame indices converted into actual time, since they are local to $F_k$ while the memory covers the whole video. Second, everything in the loop is cleared, as its information is already stored in the memory. The next loop then starts from only the question, the overview frames, and the updated memory (\cref{eq:context}).

\subsection{Answer Turn}
\label{sec:framework:answer}

A trajectory ends normally when the sampling turn triggers the ``\textit{Verify and Answer}'' goal. For this goal, the sampling turn lists the relevant key evidence spans recorded in the memory instead of a new window. The tool then samples frames from these spans again, with frame budgets proportional to their durations. After that, an answer turn replaces the memory turn, where the model checks the evidence against these frames and outputs the answer $y$. If no answer is given within $K_{\max}$ loops, we append an answer turn to the last loop to force an answer.

\section{Training Pipeline}
\label{sec:training}

\begin{figure*}[t]
\centering
\includegraphics[width=\textwidth]{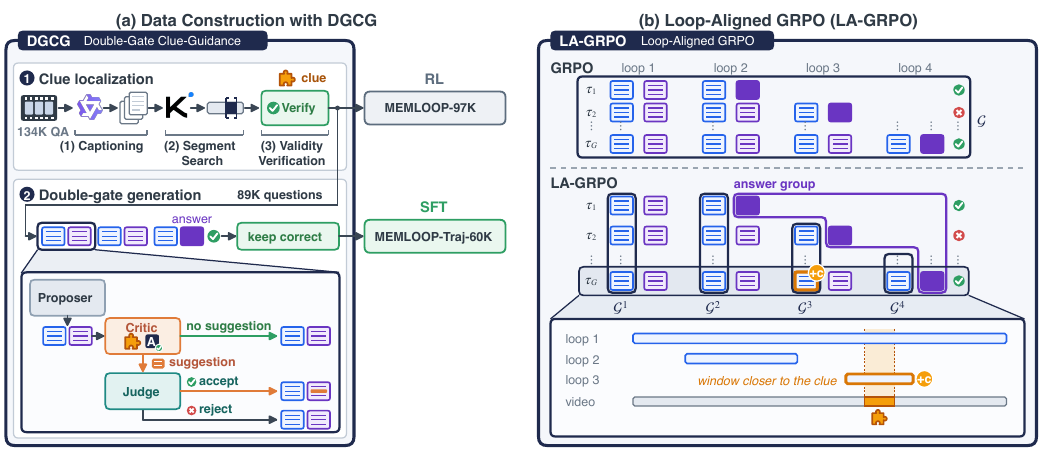}
\caption{Training pipeline of \method. (a)~\dgcg\ localizes clues and generates SFT trajectories. (b)~LA-GRPO groups each loop across trajectories and credits loops that move closer to the clue.}
\label{fig:training}
\vspace{-6pt}
\end{figure*}

Following prior RFT frameworks~\cite{videoo3,jiang2025videop2r}, we train \method\ in two stages~(\cref{fig:training}). (1)~SFT stage: we use \dgcg\ to synthesize \method-Traj-\kimiB{60K}~(\cref{sec:dgcg}), and train the base model on it to familiarize it with the iterative two-turn loop and warm it up for RL. (2)~RL stage: we propose Loop-Aligned GRPO~(\cref{sec:rl}), which groups the loops of rollouts by loop index and rewards loops that move closer to the clue, further improving the model beyond SFT.

\subsection{SFT Trajectory Construction with \dgcg}
\label{sec:dgcg}

Prior work~\cite{yang2025longvt,liu2026videotempo3,jiang2025videop2r} often synthesizes SFT trajectories by giving the generator the answer or the clue location~(the time span supporting the answer), which risks answer leakage, where a trajectory jumps to the clue without any visible reason, a behavior the model cannot reproduce at inference without the answer. To mitigate this, we propose Double-Gate Clue-Guidance~(\dgcg)~(\cref{fig:training}a), which generates trajectories guided by the ground truth yet grounded in visible evidence. \dgcg\ works in two steps as follows.

\noindent\textbf{Clue Localization.} We first localize the clue of each question for the later trajectory generation. (1)~\textit{Captioning}: Qwen3-VL-235B~\cite{bai2025qwen3vl} describes the video in detail at one frame per second. (2)~\textit{Segment Search}: with these captions, Kimi K2.5~\cite{team2026kimi} proposes candidate segments that may contain the clue. (3)~\textit{Validity Verification}: to remove wrong segments, Kimi K2.5 answers the question from the frames inside these segments alone, and we keep the segments only if it answers correctly. We detail the rationale behind our model selection in the appendix.

\noindent\textbf{Double-Gate Generation.} With the clue localized, we generate trajectories turn by turn with three models that differ in their access to the answer and the clue. In each turn, the \textbf{proposer} first writes its output, running the \method\ framework~(\cref{sec:framework}) in the same way as at inference, with access to neither the answer nor the clue. The \textbf{critic} holds the correct answer and the clue segments, and then reviews each section of this output, returning either a pass or a suggestion that points out a clue the proposer overlooked~(the first gate). The \textbf{judge} sees only what the proposer saw, and accepts a suggestion only if that visible information alone justifies it~(the second gate), after which the proposer moves on to the next turn.

\noindent\textbf{Data Construction.} We select \kimiB{130K} questions from \kimiB{22} public video QA datasets as our source data. For Clue Localization, we keep only the questions answered correctly in Validity Verification, which results in \kimiB{97K} questions with verified clue segments, \method-\kimiB{97K}, as our RL data. For Double-Gate Generation, we cap the questions per video among them, leaving 89K questions, and use Kimi K2.5 for all three models. In generation, we apply Double-Gate Generation only in the first loop, let the proposer run the later loops alone, and keep all correct trajectories. For wrong trajectories, we apply Double-Gate Generation again at a loop sampled with a bias toward later loops and let the proposer continue generation from there. As these trajectories may hold unproductive searches in their earlier memory, we use them to simulate real scenarios where the model must notice such searches and turn to other clues. We pass both the initially correct and the recovered trajectories through a final format check, and end up with \kimiB{60K} trajectories, named \method-Traj-\kimiB{60K}, for SFT. Further details are in the appendix.

\subsection{Loop-Aligned GRPO}
\label{sec:rl}


After the SFT stage, we further refine the model through RL. In this section, we first revisit GRPO~\cite{shao2024grpo}, and then introduce Loop-Aligned GRPO~(LA-GRPO) built upon it.

\noindent\textbf{Preliminary of GRPO.} Given a question $q$, GRPO samples a group of $G$ trajectories $\mathcal{G} = \{\tau_1, \dots, \tau_G\}$, assigns each a rule-based reward $r_i$, and normalizes the rewards within the group into the advantage
\begin{equation}
A_i = \frac{r_i - \mathrm{mean}(\{r_j\}_{j=1}^{G})}{\mathrm{std}(\{r_j\}_{j=1}^{G})},
\label{eq:grpo_adv}
\end{equation}
which is applied to every token of $\tau_i$ in a clipped policy-gradient objective. However, this trajectory-level advantage~(\cref{eq:grpo_adv}) gives all loops of a wrong trajectory the same negative value. In practice, wrong trajectories tend to run more loops while correct ones stop earlier, so the model may be penalized for continuing to search when all the later loops are from wrong trajectories. To mitigate this, LA-GRPO~(\cref{fig:training}b) groups the loops by loop index and computes the advantage within each group, so that such loops are no longer penalized. It further adds a loop-level reward that credits loops moving closer to the clue.

\noindent\textbf{Loop-Aligned Groups.} We group the outputs of the $G$ trajectories by loop index~(\cref{fig:training}b). With $K_i$ the number of loops of $\tau_i$, the groups are
\begin{equation}
\begin{aligned}
\mathcal{G}^k &= \{o_{i,k} \mid 1 \le i \le G,\; K_i \ge k\}, \\
\mathcal{G}^{\mathrm{ans}} &= \{o_{i,\mathrm{ans}}\}_{i=1}^{G},
\end{aligned}
\label{eq:groups}
\end{equation}
where $o_{i,k}$ is the sampling turn output of loop $k$ in $\tau_i$, and $o_{i,\mathrm{ans}}$ is the answer turn output of $\tau_i$. Each group $\mathcal{G}^{k}$ thus holds one output $o_{i,k}$ from every trajectory that reaches loop $k$. We consider all the sampling turn outputs and the answer turn output in RL. The memory turn outputs are decoded greedily and excluded, because sampling them would add randomness that misassigns credit. All rewards and advantages below are computed within these groups.

\noindent\textbf{Trajectory-Level Reward~($r_i$).} The trajectory-level reward $r_i$ is 1 if $\tau_i$ answers correctly without being forced and 0 otherwise, and is shared by all outputs of $\tau_i$.

\noindent\textbf{Loop-Level Reward~($c_{i,k}$).} The loop-level reward $c_{i,k}$ credits the sampling turn output $o_{i,k}$ when its sampling window $w_{i,k}$ moves closer to the clue segment localized in \cref{sec:dgcg}. We measure the distance of $w_{i,k}$ to the clue as the expected distance from a frame drawn uniformly inside the window to the center $\mu$ of the nearest clue segment, normalized by the video duration $D$,
\begin{equation}
d_{i,k} = \frac{1}{D}\, \mathbb{E}_{t \sim \mathcal{U}(w_{i,k})} \lvert t - \mu \rvert,
\label{eq:distance}
\end{equation}
which grows when the window is misplaced or too wide. Each loop compares its distance with the best distance of its earlier loops, and receives $c_{i,k} = \eta = 0.2$ when the distance drops below 90\% of that best (50\% for loop 2), and $c_{i,k} = 0$ otherwise. We give this reward only to correct trajectories, and only to outputs in $\mathcal{G}^k$, so outputs in $\mathcal{G}^{\mathrm{ans}}$ receive none.

\noindent\textbf{Format Penalty ($p(o)$).} We further introduce a format penalty $p(o)$ to keep the outputs in the \method\ format. It is $\min(0.5,\, n_c/n_f)$ for a malformed output and zero otherwise, where $n_c$ and $n_f$ count the outputs of correct trajectories and the malformed outputs in the group of that output. The cap $n_c/n_f$ ensures that the total penalty of a group never exceeds its number of correct trajectories, so penalizing malformed outputs never rewards wrong ones.

\begin{table*}[t]
\centering
\footnotesize
\setlength{\tabcolsep}{4pt}
\renewcommand{\arraystretch}{0.95}
\caption{Performance comparison on four long-video benchmarks. Best/second-best result among agentic models is in \textbf{bold}/\underline{underline}. Frames and Visual Tokens are averaged per question for \method\ and given as the range from the initial input to the maximum allowed tool calls for agentic baselines~(in the appendix). $^*$ marks results we reproduced with the official code. -- indicates unavailable results.}
\label{tab:main}
\begin{tabular}{lccccccc}
\toprule
\multirow{2}{*}{Model} & \multirow{2}{*}{Frames} & \multirow{2}{*}{Visual Tokens} & LVBench & Video-MME & MLVU & LongVideoBench & \multirow{2}{*}{Avg} \\
\cmidrule(lr){4-4}\cmidrule(lr){5-5}\cmidrule(lr){6-6}\cmidrule(lr){7-7}
 & & & Overall & w/o sub. & Test & Val & \\
\midrule
\multicolumn{8}{l}{\textbf{\emph{Proprietary models}}} \\
GPT-4o~\cite{openai2024gpt4o} & 384 & -- & 30.8 & 71.9 & 65.5$^*$ & 66.7 & 58.7 \\
Gemini 1.5 Pro~\cite{gemini2024} & $\le$1 fps & -- & 33.1 & 75.0 & -- & 64.0 & -- \\
\midrule
\multicolumn{8}{l}{\textbf{\emph{Larger open-source models}}} \\
Qwen2.5-VL-72B~\cite{bai2025qwen25vl} & 768 & 24576 & 47.3 & 73.3 & 58.0 & 60.7 & 59.8 \\
Qwen3-VL-235B-A22B~\cite{bai2025qwen3vl} & $\le$2048 & -- & 67.7 & 79.2 & -- & -- & -- \\
Kimi K2.5~\cite{team2026kimi} & 2048 & -- & 75.9 & 83.2 & -- & -- & -- \\
\midrule
\multicolumn{8}{l}{\textbf{\emph{Qwen2.5-VL-7B based}}} \\
Qwen2.5-VL-7B~\cite{bai2025qwen25vl} & 256 & 32768 & 39.1$^*$ & 63.0$^*$ & 51.6$^*$ & 54.3$^*$ & 52.0 \\
LongVT~\cite{yang2025longvt} & [768, 1280] & [49152, 81920] & 41.3 & 54.9$^*$ & 41.6$^*$ & 46.0$^*$ & 46.0 \\
Video-MTR~\cite{xie2025video} & [40, 80] & [5120, 10240] & 42.3 & 62.7 & 50.4 & 57.1 & 53.1 \\
VideoTemp-o3~\cite{liu2026videotempo3} & [1024, 2240] & [32768, 71680] & 43.0 & 64.5 & 51.8$^*$ & 57.5$^*$ & 54.2 \\
Video-o3~\cite{videoo3} & [768, 6912] & [16384, 65536] & 47.6 & \underline{66.5} & \underline{57.6}$^*$ & \underline{60.5} & \underline{58.0} \\
LOVE-R1~\cite{fu2025lover1} & [768, 832] & [12288, 20480] & \underline{48.2} & 66.2 & 54.6$^*$ & 60.1& 57.3 \\
\rowcolor[RGB]{230,242,255}\method~(7B) & 220.7 & 21586 & \textbf{58.1} & \textbf{68.9} & \textbf{64.3} & \textbf{64.7} & \textbf{64.0} \\
\midrule
\multicolumn{8}{l}{\textbf{\emph{Qwen3-VL-8B based}}} \\
Qwen3-VL-8B~\cite{bai2025qwen3vl} & 256 & 25088 & 46.2 & 68.1 & 59.4 & 59.9 & 58.4 \\
VideoSeeker~\cite{zhao2026videoseeker} & [256, 576] & [28160, 63360] & -- & \underline{68.1} & -- & \underline{66.5} & -- \\
ParaVT~\cite{yang2026paravt} & [64, 304] & [37632, 49392] & 39.8 & 62.1 & 52.8$^*$ & 60.4 & 53.8 \\
VideoBrain~\cite{zou2026videobrain} & [16, 56] & -- & 41.3 & -- & 46.9 & 53.3 & -- \\
Open-o3-Video-v2~\cite{meng2026openo3videov2} & [96, 216] & 32768 & 53.9 & 67.9 & \underline{63.6}$^*$ & 63.6$^*$ & \underline{62.2} \\
VTS~\cite{zhang2026vts} & [64, 1280] & 7168 & \underline{54.7} & 67.5 & 58.2 & 57.5$^*$ & 59.5 \\
\rowcolor[RGB]{230,242,255}\method~(8B) & 201.2 & 15663 & \textbf{61.8} & \textbf{72.2} & \textbf{69.9} & \textbf{70.3} & \textbf{68.6} \\
\bottomrule
\end{tabular}
\end{table*}

\noindent\textbf{Loop-Aligned Advantage Computation.} The total reward of an output $o \in \{o_{i,k}, o_{i,\mathrm{ans}}\}$ of $\tau_i$ is defined as
\begin{equation}
R(o) = r_i + \mathbf{1}[o = o_{i,k}]\, c_{i,k} - p(o).
\label{eq:score}
\end{equation}
The advantage of $o$ is then computed only against the other outputs in its group $\mathcal{G} \in \{\mathcal{G}^k, \mathcal{G}^{\mathrm{ans}}\}$,
\begin{equation}
A(o) = \mathbf{1}\big[0 < n_c < |\mathcal{G}|\big] \big(R(o) - \bar{R}_{\mathcal{G}}\big),
\label{eq:loop_adv}
\end{equation}
where $\bar{R}_{\mathcal{G}}$ is the mean total reward in $\mathcal{G}$ and we omit the normalization~\cite{liu2025understanding}. We introduce the indicator as a \textbf{comparability requirement}~\cite{yu2026dapo}: a group that does not contain both a correct and an incorrect trajectory cannot be compared, so its advantages are set to zero, \ie, $A(o)=0$ when $n_c=0$ or $n_c=|\mathcal{G}|$. We want to note that this requirement prevents the RL from collapsing~(\cref{sec:results:ablation}). The objective of LA-GRPO is then
\begin{equation}
\begin{aligned}
&\mathcal{J}_{\text{LA-GRPO}}(\theta) = \mathbb{E}_{q,\{\tau_i\}} \Bigg[ \frac{1}{|\mathcal{O}|} \sum_{o \in \mathcal{O}} \min\big(\rho(o) A(o), \\
&\qquad\qquad \mathrm{clip}(\rho(o), 1-\epsilon, 1+\epsilon) A(o)\big) \Bigg],
\end{aligned}
\label{eq:objective}
\end{equation}
where $\mathcal{O}$ is the set of trained outputs with nonzero advantage and $\rho(o)$ is the probability ratio of output $o$ between the current and the old policy.

\section{Experimental Setup}
\label{sec:setup}

\noindent\textbf{Two-Stage Training.} We train \method\ on two base MLLMs, Qwen2.5-VL-7B-Instruct~\cite{bai2025qwen25vl} and Qwen3-VL-8B-Instruct~\cite{bai2025qwen3vl}, with the same recipe. For SFT, we perform one epoch on \method-Traj-\kimiB{60K}. For RL, we run 200 LA-GRPO steps on questions from \method-\kimiB{97K} whose SFT pass rate lies between 0.375 and 0.875, ordered from easy to hard. The model after the SFT stage is referred to as \method-SFT, and the final model as \method. 

\noindent\textbf{Benchmarks.} We evaluate on four long-video benchmarks, LVBench~\cite{wang2025lvbench}, Video-MME~\cite{fu2025videomme}, MLVU~\cite{zhou2025mlvu} and LongVideoBench~\cite{wu2024longvideobench}, which together cover hour-long videos, multiple-choice questions on every video length, and multi-task long-video understanding. We evaluate every benchmark on all its questions without subtitles, and report multiple-choice accuracy per benchmark together with the average over the four.

\noindent\textbf{Baselines.}~(1)~\emph{Upper-bound references.} We report proprietary models GPT-4o~\cite{openai2024gpt4o} and Gemini 1.5 Pro~\cite{gemini2024} and large open-source models Qwen2.5-VL-72B-Instruct~\cite{bai2025qwen25vl}, Qwen3-VL-235B-A22B~\cite{bai2025qwen3vl} and Kimi~K2.5~\cite{team2026kimi} as references. (2)~\emph{Base models.} We compare against Qwen2.5-VL-7B-Instruct~\cite{bai2025qwen25vl} and Qwen3-VL-8B-Instruct~\cite{bai2025qwen3vl} with uniform sampling and chain-of-thought prompting. (3)~\emph{Agentic models with the same base models.} On Qwen2.5-VL-7B, we compare against Video-o3~\cite{videoo3}, LOVE-R1~\cite{fu2025lover1}, Video-MTR~\cite{xie2025video}, VideoTemp-o3~\cite{liu2026videotempo3} and LongVT~\cite{yang2025longvt}. On Qwen3-VL-8B, we compare against VideoSeeker~\cite{zhao2026videoseeker}, ParaVT~\cite{yang2026paravt}, VideoBrain~\cite{zou2026videobrain}, Open-o3-Video-v2~\cite{meng2026openo3videov2} and VTS~\cite{zhang2026vts}. We use the numbers reported in their publications and fill missing cells with our own runs when applicable. We present all details in the appendix.

\section{Results}
\label{sec:results}

Our experiments focus on five research questions. (1) How does \method\ perform on long-video benchmarks (\cref{sec:results:main})? (2) What makes \method\ effective (\cref{sec:results:ablation})? (3) What are the advantages of \method\ on long videos (\cref{sec:results:harness})? (4) Does the memory of \method\ capture the key information in the video (\cref{sec:results:reuse})? (5) What are the success and failure modes of \method\ (\cref{sec:results:cases})?

\subsection{Main Results}
\label{sec:results:main}

The main evaluation results of \method\ and the baselines are shown in \cref{tab:main}. Compared with prior agentic models, \method\ achieves the best average accuracy with both Qwen2.5-VL-7B and Qwen3-VL-8B as the base model, setting \textbf{SotA results across four benchmarks} for each and surpassing the previous SotA by 6.0\% and 6.4\% on average. In contrast to prior agentic models that improve on some benchmarks but fall below their base model on others (e.g., LongVT drops by 8.1\% on Video-MME with Qwen2.5-VL-7B, and VTS by 2.4\% on LongVideoBench with Qwen3-VL-8B), \method\ delivers \textbf{consistent gains across all benchmarks} over its base model, ranging from \textbf{5.9\% to 19.0\%} with Qwen2.5-VL-7B and from \textbf{4.1\% to 15.6\%} with Qwen3-VL-8B. This consistency underscores the effectiveness and generalizability of \method's design of an iterative two-turn loop with an active external multimodal memory. Notably, in terms of frames, \method\ views only 221 and 201 distinct frames per question on average with the two base models, fewer than even the minimum of many prior agentic models (e.g., 768 for Video-o3 and LOVE-R1, and 256 for VideoSeeker), highlighting the frame efficiency of \method. To our surprise, the 7B model even surpasses Qwen2.5-VL-72B, a model ten times its size, on average, and outperforms the proprietary GPT-4o and Gemini 1.5 Pro on some benchmarks~(e.g., LVBench). We further analyze the success and failure modes of \method\ in \cref{sec:results:cases}.

\begin{table}[t]
\centering
\scriptsize
\setlength{\tabcolsep}{2pt}
\caption{Ablation study of \method~(7B) on two-stage training, LA-GRPO, and \method\ framework. Best result in \textbf{bold}.}
\label{tab:ablation}
\begin{tabular}{@{}lccccc@{}}
\toprule
Model & LVBench & \begin{tabular}[c]{@{}c@{}}Video-\\MME\end{tabular} & MLVU & \begin{tabular}[c]{@{}c@{}}LongVideo-\\Bench\end{tabular} & Avg \\
\midrule
\multicolumn{6}{l}{\emph{Two-Stage Training}} \\
\rowcolor[RGB]{230,242,255}- \method~(Ours) & \textbf{58.1} & \textbf{68.9} & \textbf{64.3} & \textbf{64.7} & \textbf{64.0}$_{\textcolor[RGB]{0,150,0}{+12.0}}$ \\
- SFT-only (\method-SFT) & 54.1 & 66.1 & 63.7 & 62.2 & 61.5$_{\textcolor[RGB]{0,150,0}{+9.5}}$ \\
- RL-only (without SFT) & 44.5 & 63.2 & 50.4 & 57.5 & 53.9$_{\textcolor[RGB]{0,150,0}{+1.9}}$ \\
\midrule
\multicolumn{6}{l}{\emph{LA-GRPO}} \\
\rowcolor[RGB]{230,242,255}- \method~(Ours) & \textbf{58.1} & \textbf{68.9} & \textbf{64.3} & \textbf{64.7} & \textbf{64.0}$_{\textcolor[RGB]{0,150,0}{+12.0}}$ \\
- w/o loop-level reward & 55.8 & 68.0 & 62.0 & 63.7 & 62.4$_{\textcolor[RGB]{0,150,0}{+10.4}}$ \\
- w/o comparability requirement & 49.3 & 63.3 & 61.0 & 59.7 & 58.3$_{\textcolor[RGB]{0,150,0}{+6.3}}$ \\
- w/o format penalty & 56.2 & 67.1 & 63.0 & 64.2 & 62.6$_{\textcolor[RGB]{0,150,0}{+10.6}}$ \\
\midrule
\multicolumn{6}{l}{\emph{\method\ Framework}} \\
- SFT on \method-Traj~($\sim$86\%) & 55.3 & 66.6 & 61.0 & 60.4 & 60.8$_{\textcolor[RGB]{0,150,0}{+8.8}}$ \\
- SFT on CoT data & 42.3 & 61.6 & 51.6 & 56.5 & 53.0$_{\textcolor[RGB]{0,150,0}{+1.0}}$ \\
\midrule
Baseline: Qwen2.5-VL-7B & 39.1 & 63.0 & 51.6 & 54.3 & 52.0 \\
\bottomrule
\end{tabular}
\end{table}

\begin{figure}[t]
\centering
\includegraphics[width=0.95\linewidth]{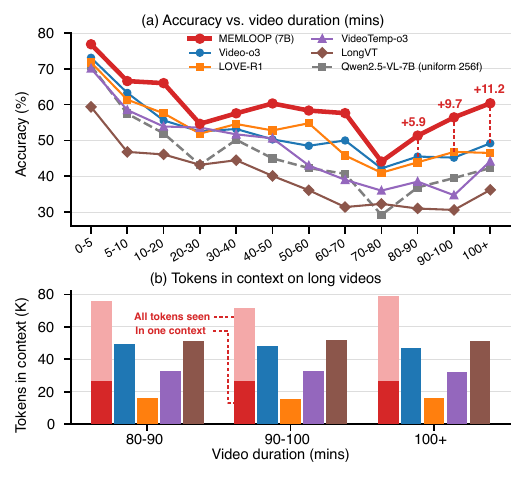}
\caption{(a)~Accuracy against video duration. (b)~Tokens~(visual and text) per question on long videos.}
\label{fig:duration}
\vspace{-6pt}
\end{figure}

\subsection{Ablation Study}
\label{sec:results:ablation}

To understand what makes \method\ effective, we perform an ablation study on the two-stage training, LA-GRPO, and the \method\ framework~(\cref{tab:ablation}).

\noindent\textbf{Two-Stage Training.} SFT-only and RL-only improve the baseline by 9.5\% and 1.9\% respectively, while combining both yields a larger gain of 12.0\%. This suggests that single-stage training is insufficient, and that the two stages together further extend the capability of the model.

\noindent\textbf{LA-GRPO.} We ablate the loop-level reward, the comparability requirement and the format penalty one at a time. Removing any of them causes a notable drop, sometimes even below SFT-only, which indicates that all components of LA-GRPO are necessary. Among them, the comparability requirement matters most for stable training, and removing it drops the average accuracy 3.2\% below SFT-only. Without it, groups in which all trajectories are correct can still yield negative advantages due to the loop-level reward, putting a negative push on the model's outputs. In practice, after \texttt{</think>}, the model keeps opening another \texttt{<think>} block instead of \texttt{<sample\_frame>}~(the negative pushes suppress this token), and the training collapses.

\noindent\textbf{\method\ Framework.} We evaluate the \method\ framework against CoT~\cite{wei2022chain} reasoning. We first let Kimi K2.5 answer every question of \method-Traj-\kimiB{60K} from 64 uniformly sampled frames in a single call, reasoning step by step before the answer, and keep the traces with correct answers as the CoT data. We then use the questions on which both the CoT traces and our trajectories are correct for SFT in this ablation study, ending with about 86\% of the questions in \method-Traj-\kimiB{60K}. On the same questions, SFT on \method-Traj outperforms SFT on CoT data by 7.8\% on average, showing that the advantage of \method\ comes from its framework rather than from the training questions alone. Setup details are in the appendix.

\subsection{Advantages of \method\ on Long Videos}
\label{sec:results:harness}

\cref{sec:results:main,sec:results:ablation} confirm the effectiveness and generalizability of the \method\ framework. In this section, we further analyze its advantages on long videos. We visualize the accuracy of \method\ (7B) and the agentic baselines on all 6,088 questions of the four benchmarks against the duration of their videos~(\cref{fig:duration}a, details in the appendix). Although accuracy drops with video length for every model, \method\ achieves \textbf{the highest accuracy across all 12 bins}, and its lead over the strongest agentic model is largest beyond 80 minutes, reaching \textbf{5.9\% to 11.2\%}. We try to explain this advantage through how the memory affects token consumption~(\cref{fig:duration}b). \method\ samples new frames in every loop and clears them once their evidence is recorded in the memory, so although each context window holds only about 26K tokens~(red), it accesses 72K to 79K tokens in total on videos over 80 minutes~(pink), while the other agentic models are bounded by their context at about 50K. We highlight that \method\ is not only efficient with visual tokens on average~(\cref{tab:main}), but \textbf{its memory also allows it to process more tokens in long videos when needed}.

\subsection{Informativeness of the Memory}
\label{sec:results:reuse}

\begin{figure}[t]
\centering
\includegraphics[width=0.95\linewidth]{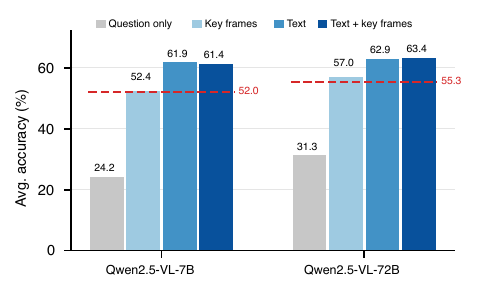}
\caption{Answering from the memory of \method\ without the video. Red dashed lines: uniform 256 frames.}
\label{fig:memory_reader}
\end{figure}

To examine whether the memory captures the key information in the video, we give the final memory that \method~(7B) wrote for each question to the base Qwen2.5-VL-7B and Qwen2.5-VL-72B, which answer each question from the memory alone without watching the video~(\cref{fig:memory_reader}, details in the appendix). With only the key frames from the memory~($\sim$2.0 on average), both models already match or outperform the uniform sampling baseline with 256 frames (red dashed lines), indicating that the memory captures the frames relevant to the question. With only the text from the memory, both models perform 9.5\% and 5.9\% better than with the key frames, indicating that the text holds a more comprehensive understanding of the video. Combining the two enables both models to \textbf{outperform the uniform sampling baseline} by 9.4\% and 8.2\%. These results show that \textbf{the memory of \method\ captures the key information in a compact form}. We further analyze the possibility of reusing the memory written for some questions of a video to answer its other questions in the appendix, mimicking real-world streaming and product settings~\cite{di2025streaming} where a single video may receive tens or hundreds of related questions.

\subsection{Case Study}
\label{sec:results:cases}

\begin{figure}[t]
\centering
\includegraphics[width=0.95\linewidth]{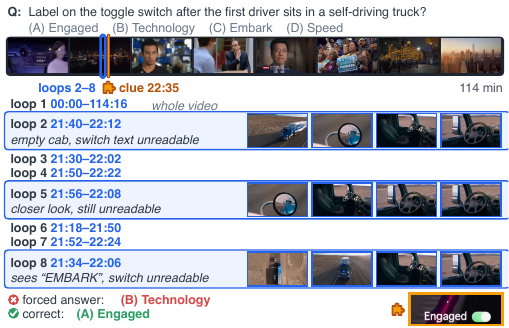}
\caption{A failure case of \method\ on LVBench.}
\label{fig:cases}
\end{figure}

\cref{fig:paradigms}c shows a typical success. Guided by the memory of loop 1, which records a frog on a hand at 16:04, the model samples densely around this time in loop 2, finds the bright green frog on the shoulder, and records it as the key evidence before verifying and answering. \cref{fig:cases} shows a failure of re-sampling near a candidate location. On a 114-minute video, loop 1 scans the whole video and every later loop samples a window of about 30 seconds between 21:18 and 22:24, where the cab is empty and the switch is unreadable. The windows drift back and forth but never reach the clue at 22:35, and the forced answer is wrong. We note that such re-sampling can be useful, since a small shift can land on the clue once the search is close, but the model may also circle in place until the loop budget is spent. We provide more examples, including a success of this re-sampling strategy, in the appendix.

\section{Conclusion}
\label{sec:conclusion}

We presented \method, an agentic framework that reasons over long videos through an iterative two-turn loop with an active external multimodal memory, expanding video coverage with minimal context growth. To train it, we proposed \dgcg\ to synthesize SFT trajectories and LA-GRPO for finer credit assignment in RL. With Qwen2.5-VL-7B and Qwen3-VL-8B as the base model, \method\ achieves the best average accuracy among agentic models on four long-video benchmarks, and the 7B model even surpasses Qwen2.5-VL-72B on three\ out of four benchmarks. Our ablation studies further confirm the effectiveness of the framework, the two-stage training, and LA-GRPO, and our analysis shows that the memory is informative.

{
    \small
    \bibliographystyle{ieeenat_fullname}
    \bibliography{main}
}

\clearpage
\setcounter{page}{1}
\maketitlesupplementary

\begin{figure*}[t]
\centering
\includegraphics[width=\textwidth]{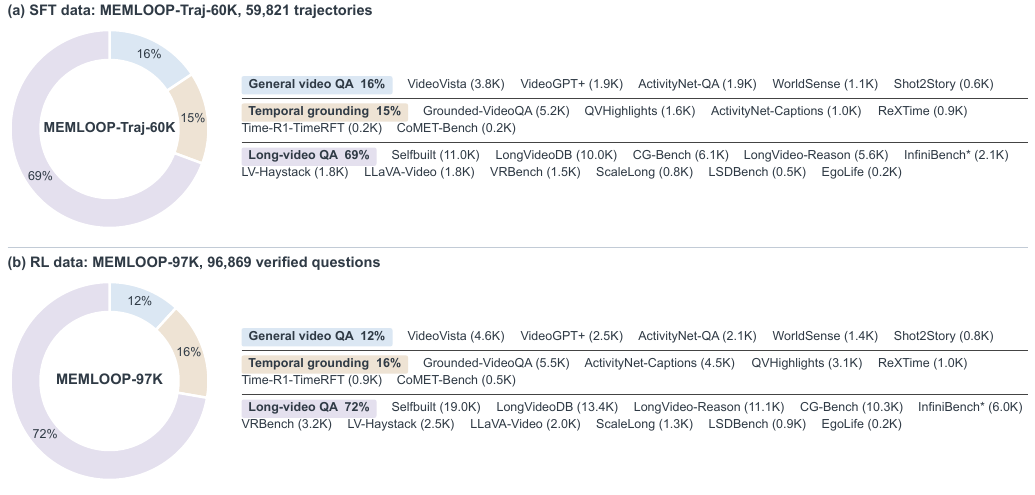}
\caption{Distribution of our training data over \kimiB{22} public video QA datasets. (a)~Trajectories in \method-Traj-\kimiB{60K} for SFT. (b)~Questions in \method-\kimiB{97K} for RL. \kimiB{$^*$We do not use the TVQA part of InfiniBench.}}
\label{fig:data_distribution}
\end{figure*}

We provide additional details for the main content in the following sections:
\begin{itemize}
\item Limitations (\cref{sec:supp:limitations})
\item Data Collection (\cref{sec:supp:data})
\item Implementation Details (\cref{sec:supp:impl})
\item Baseline Protocols (\cref{sec:supp:baselines})
\item Advantages of \method\ on Long Videos (\cref{sec:supp:duration})
\item Answering from the Memory (\cref{sec:supp:reader})
\item Reusing the Memory (\cref{sec:supp:reuse})
\item Reinforcement Learning Setup (\cref{sec:supp:rl})
\item More Case Studies (\cref{sec:supp:cases})
\item Prompts (\cref{sec:supp:prompts})
\end{itemize}

\section{Limitations}
\label{sec:supp:limitations}
Despite its strong results, \method\ has several limitations, which we discuss below and leave to future work.

\noindent\textbf{Scope of evaluation.} Although we evaluate \method\ comprehensively on four long-video benchmarks, most of their questions rely on one or a few short segments, while real-world questions can call for more diverse and creative strategies~\cite{jiang2023brainteaser,kraaijveld2025columbus}, such as recalling an earlier scene. Recent benchmarks~\cite{chen2025cg,cheng2026video} make some initial attempts, but evaluating such strategies remains underexplored. In addition, all four benchmarks are multiple-choice, which can introduce bias and uncertainty into the measured accuracy~\cite{zheng2024large,zhang2026likelihood}. Building long-video benchmarks that require more diverse strategies and cover more question types can be a promising direction for future work.

\noindent\textbf{Memory design.} \method\ makes an initial attempt at an active multimodal memory for long videos, and training on the recovered trajectories~(\cref{sec:supp:rereview}) teaches the model to work with unproductive searches in its memory. However, wrong information or perception errors~\cite{jiang2024marvel,tong2024eyes} in the memory can affect subsequent reasoning and may even lead to hallucination~\cite{xia2025rethinking,li2023evaluating}~(\cref{fig:reader_cases}). Text-based agents have explored more explicit memory operations, such as updating, pruning, or selectively trusting stored content~\cite{chhikara2025mem0,packer2023memgpt,liu2026sedm,sun2026learningtrustselectivecontext}. In the future, we plan to explore how these ideas transfer to video memory.

\section{Data Collection}
\label{sec:supp:data}

Our training data come from \kimiB{22} public video QA datasets, and 4 benchmarks are held out for evaluation. \kimiB{For InfiniBench, we exclude its TVQA part from the beginning and do not use it.}

\textbf{Training data.} \cref{fig:data_distribution} shows the distribution of \method-Traj-\kimiB{60K} and \method-\kimiB{97K} over the \kimiB{22} datasets, grouped into three categories. \textbf{General video QA} covers datasets of short videos, with an average duration of 2.6 minutes. \textbf{Long-video QA} covers datasets of long videos, with an average duration of 27 minutes. \textbf{Temporal grounding} covers datasets that ask when an event happens in a video, and the answer is a time span. All questions across the three categories are multiple-choice, open-ended, time-span or counting questions. 

\textbf{Evaluation benchmarks.} LVBench, Video-MME, MLVU and LongVideoBench are used only for evaluation and never enter training.

\subsection{Clue Localization}
\label{sec:supp:clue_models}

This section details the three steps of clue localization and the models we use.

\noindent\textbf{Captioning.} We first use Qwen3-VL-235B to describe each video in detail at one frame per second, with one caption for every 64 frames, and share these captions among all questions of the video.

\noindent\textbf{Segment Search.} We then give Kimi K2.5 the captions of the whole video in a single call, together with the question, the options and the answer, and ask it to propose candidate segments that may contain the clue. 

\noindent\textbf{Validity Verification.} Finally, Kimi K2.5 answers the question from the frames inside the candidate segments alone~(one frame per second, at most 30), and we keep a segment only if it answers correctly. We judge the answer $\hat{y}$ of Kimi K2.5 against the ground truth $y$ by the question type,
\begin{equation}
c(\hat{y}) =
\begin{cases}
\mathbf{1}[\hat{y} = y], & \text{multiple-choice/counting},\\
\mathrm{Judge}(q, y, \hat{y}), & \text{open-ended},\\
\mathbf{1}[\hat{y} = \textsc{Yes}], & \text{time-span},
\end{cases}
\label{eq:validity}
\end{equation}
where $\mathrm{Judge}(q, y, \hat{y}) \in \{0, 1\}$ is given by Kimi K2.5, which decides whether $\hat{y}$ states the same thing as the ground truth $y$ for the question $q$. For a time-span question, we instead ask Kimi K2.5 whether the event in the question is clearly shown in the frames, and $\hat{y}$ is its YES or NO answer. Specifically, we first verify each segment alone, and label the question as \textit{single} if exactly one segment passes. If we find that several segments pass, we label the question as \textit{repeated} and keep all of them. If no segment passes alone, we further verify all segments together, and label the question as \textit{multi} if they pass. Finally, we drop all remaining questions without a verified segment. The questions that pass form \method-\kimiB{97K}, which we use for RL~(\cref{sec:supp:rl}).

\noindent\textbf{Human validation.} To select the models, we conduct a human validation experiment on 500 CG-Bench questions with human-annotated clue segments, and measure how often the output segments overlap the human clue~(\cref{tab:clue_models}). For Segment Search, Claude Opus 5.5~\cite{anthropic2026opus55} hits the clue most often, while GPT-6 Sol~\cite{openai2026gpt6} follows. Kimi K2.5 reaches a hit rate close to that of GPT-6 Sol, while DeepSeek V3.2~\cite{liu2025deepseek} hits the clue least often. We use Kimi K2.5 for Segment Search. For Validity Verification, we also use Kimi K2.5 for two reasons. First, we want to keep the model choice consistent with Segment Search. Second, Kimi K2.5 passes the largest share of questions, which retains more questions for Double-Gate Generation. Among the questions it passes, the kept segments overlap the human clue in 78.8\% of them.

\begin{table}[t]
\centering
\footnotesize
\setlength{\tabcolsep}{4pt}
\caption{Model comparison for clue localization on 500 CG-Bench~\cite{chen2025cg} questions. Hit~(\%) measures how often the output segments overlap the human clue, and Pass~(\%) how often the model answers the question correctly given only the frames inside these segments. The best results are in \textbf{bold}.}
\label{tab:clue_models}
\textbf{(a)} Segment Search\\[2pt]
\begin{tabular}{lcc}
\toprule
Model & Hit (\%) $\uparrow$ & IoU $\uparrow$ \\
\midrule
Claude Opus 5.5 & \textbf{81.2} & 29.9 \\
GPT-6 Sol & 75.2 & \textbf{31.8} \\
Kimi K2.5 & 70.6 & 27.7 \\
DeepSeek V3.2 & 68.2 & 26.4 \\
\bottomrule
\end{tabular}
\\[8pt]
\textbf{(b)} Validity Verification\\[2pt]
\begin{tabular}{lc}
\toprule
Model & Pass (\%) \\
\midrule
Qwen3-VL-235B & 59.4 \\
GPT-6 Sol & 63.6 \\
Kimi K2.5 & \textbf{67.0} \\
\bottomrule
\end{tabular}
\end{table}

\subsection{Recovering Wrong Trajectories}
\label{sec:supp:rereview}

This section details how we apply Double-Gate Generation~(\cref{sec:dgcg}) again to the 26,466 wrong multiple-choice trajectories that already pass the rules in~\cref{sec:supp:filters}. For a trajectory with $L$ loops, we first choose the loop $t$ where Double-Gate Generation is applied. We set $t = 2$ when $L \le 3$, and otherwise sample $t \in \{2, \dots, t_{\max}\}$ with $t_{\max} = \min(L-1, 7)$ and weights
\begin{equation}
w_t = 1 - T_0 \left( \frac{t_{\max} - t}{t_{\max} - 2} \right)^{k}, \quad T_0 = 0.8, \; k = 2,
\end{equation}
normalized over $t$, which favors later loops. We then keep the loops before $t$ unchanged and discard the rest. At loop $t$, we apply Double-Gate Generation to both turns. Finally, the proposer continues alone until it answers, within the same budget of $K_{\max} = 8$ loops. As a result, 7,302 of the 26,466 trajectories~(27.6\%) become correct, and we add them to \method-Traj-\kimiB{60K}.

\subsection{Format Check}
\label{sec:supp:filters}

We add a trajectory generated by \dgcg\ to \method-Traj-\kimiB{60K} only if the proposer's own final answer is correct and given in the ``\textit{Verify and Answer}'' loop, where we judge the final answer as in \cref{eq:validity}, except that a time-span answer is considered correct if its IoU with a ground-truth span is at least 0.5, or if it contains a ground-truth span and is no longer than 10 seconds. We further check these trajectories with the following rules.
\begin{itemize}
\item \textbf{Key frame outside the evidence.} A trajectory is discarded if the key frame of any memory entry lies outside the key evidence spans of that entry.
\item \textbf{Shifted frame indices.} A trajectory is discarded if, in the memory turn, the observation of the first few frames describes a key frame kept in the memory instead of the newly sampled frames, which shifts every later frame index by one.
\item \textbf{Output format.} A trajectory is discarded if (1)~the output of any turn does not follow the \method\ format or contains invalid JSON, (2)~the memory turn refers to a frame index beyond the returned frames, or (3)~any SFT sample exceeds the sequence cutoff of 32,768 tokens.
\item \textbf{Repeated window.} If a loop samples a window identical to one sampled earlier in the same trajectory, we remove this loop from the SFT samples and keep the rest of the trajectory. Unlike the rules above, this rule only adjusts a trajectory and does not discard it.
\end{itemize}
The initially correct and the recovered trajectories~(\cref{sec:supp:rereview}) that pass these rules form \method-Traj-\kimiB{60K}, with \kimiB{59,821} trajectories and \kimiB{146,896} SFT samples in total, where each sample is one loop.

\section{Implementation Details}
\label{sec:supp:impl}

This section details the settings of the \method\ framework and of the two training stages.

\noindent\textbf{\method\ Framework.} We first give the model an overview of 32 frames spread evenly over the video~(128 visual tokens per frame). In each loop, a sampling call returns 64 frames spread evenly over its window~(256 visual tokens per frame), and each memory entry keeps its key frame in the context. A trajectory runs at most $K_{\max} = 8$ loops. During evaluation, we decode with temperature 0.2 and at most 4,096 new tokens per turn. The token counts above are for Qwen2.5-VL-7B, and the same frames give 98 and 196 visual tokens per frame for Qwen3-VL-8B. We provide the pseudo-code of a \method\ trajectory in \cref{fig:supp:pseudocode}.

\par\medskip\noindent
\begin{minipage}{\linewidth}
\footnotesize
\setlength{\tabcolsep}{0pt}
\begin{tabular}{@{}r@{\hspace{6pt}}p{\dimexpr\linewidth-6pt-1.6em\relax}@{}}
\toprule
\multicolumn{2}{@{}l@{}}{\textbf{Input:} video $V$, question $q$, model $\pi_\theta$, at most $K_{\max}$ loops} \\
\multicolumn{2}{@{}l@{}}{\textbf{Output:} answer $y$} \\
\midrule
1: & $O \gets$ 32 overview frames of $V$, \ $M_0 \gets \emptyset$ \\
2: & \textbf{for} $k = 1, \dots, K_{\max}$ \textbf{do} \\
3: & \hspace{1em}$C_k \gets (q, O, M_{k-1})$ \\
4: & \hspace{1em}$(t^{(s)}_k, a_k) \sim \pi_\theta(\cdot \mid C_k)$ \hfill $\triangleright$ sampling turn \\
5: & \hspace{1em}$F_k \gets \mathrm{Sample}(V, a_k)$ \\
6: & \hspace{1em}\textbf{if} the goal in $a_k$ is ``\textit{Verify and Answer}'' \textbf{then} \\
7: & \hspace{2em}$y \sim \pi_\theta(\cdot \mid C_k, t^{(s)}_k, a_k, F_k)$ \hfill $\triangleright$ answer turn \\
8: & \hspace{2em}\textbf{return} $y$ \\
9: & \hspace{1em}$(t^{(m)}_k, m_k) \sim \pi_\theta(\cdot \mid C_k, t^{(s)}_k, a_k, F_k)$ \hfill $\triangleright$ memory turn \\
10: & \hspace{1em}\textbf{if} $k = K_{\max}$ \textbf{then} \\
11: & \hspace{2em}$y \sim \pi_\theta(\cdot \mid C_k, t^{(s)}_k, a_k, F_k, t^{(m)}_k, m_k)$ \hfill $\triangleright$ forced answer \\
12: & \hspace{2em}\textbf{return} $y$ \\
13: & \hspace{1em}$M_k \gets M_{k-1} \oplus m_k$ \\
14: & \hspace{1em}clear $t^{(s)}_k$, $a_k$, $F_k$, $t^{(m)}_k$ \\
\bottomrule
\end{tabular}
\captionof{figure}{Pseudo-code of a \method\ trajectory.}
\label{fig:supp:pseudocode}
\end{minipage}
\bigskip

\noindent\textbf{SFT.} We fine-tune all parameters except the vision tower for one epoch, with a learning rate of $10^{-5}$~(cosine decay, warmup ratio 0.1) and a global batch size of 32. We set the sequence cutoff to 32,768 tokens and train in bf16 precision with gradient checkpointing and DeepSpeed ZeRO-3.

\noindent\textbf{CoT data.} For the ablation on the \method\ framework~(\cref{sec:results:ablation}), Kimi K2.5 answers each question in a single call from 64 uniformly sampled frames~(256 visual tokens per frame) with the prompt in \cref{fig:prompt_cot}, and we keep the traces with correct answers. We then train one model on these CoT traces and one on our trajectories of the same questions, with the same settings as SFT. The model trained on the CoT data is evaluated with 256 uniformly sampled frames and chain-of-thought prompting.

\noindent\textbf{LA-GRPO.} We provide the RL settings in \cref{sec:supp:rl}.

\section{Baseline Protocols}
\label{sec:supp:baselines}

The agentic baselines in \cref{tab:main} are evaluated under their own protocols, which we summarize in \cref{tab:baselines}. We also describe how we count frames and visual tokens and how we run the base models and the upper-bound references.

\begin{table*}[t]
\centering
\footnotesize
\setlength{\tabcolsep}{5pt}
\caption{Evaluation settings of the agentic baselines that call tools. The initial input is given before any tool call. Each model can then sample up to a maximum number of windows, and each sampled window returns at most the listed frames and tokens. The last two columns are the ranges reported in \cref{tab:main}. $^*$ Open-o3-Video-v2 and VTS add no tokens per sampled window, as the former divides one budget of 32,768 visual tokens over all frames and the latter keeps only the frames of the current node in context. -- indicates unavailable results.}
\label{tab:baselines}
\begin{tabular}{lccccccc}
\toprule
\multirow{2}{*}{Method} & \multicolumn{2}{c}{Initial input} & \multirow{2}{*}{Max sampled windows} & \multicolumn{2}{c}{Per sampled window} & \multirow{2}{*}{Frames} & \multirow{2}{*}{Visual tokens} \\
\cmidrule(lr){2-3}\cmidrule(lr){5-6}
 & Frames & Tokens & & Frames & Tokens & & \\
\midrule
LongVT & 768 & 49152 & 4 & 128 & 8192 & [768, 1280] & [49152, 81920] \\
Video-MTR & 40 & 5120 & 2 & 20 & 2560 & [40, 80] & [5120, 10240] \\
VideoTemp-o3 & 1024 & 32768 & 19 & 64 & 2048 & [1024, 2240] & [32768, 71680] \\
Video-o3 & 768 & 16384 & 8 & 768 & 6144 & [768, 6912] & [16384, 65536] \\
LOVE-R1 & 768 & 12288 & 2 & 32 & 4096 & [768, 832] & [12288, 20480] \\
VideoSeeker & 256 & 28160 & 5 & 64 & 7040 & [256, 576] & [28160, 63360] \\
ParaVT & 64 & 37632 & 15 & 16 & 784 & [64, 304] & [37632, 49392] \\
VideoBrain & 16 & -- & 5 & 8 & -- & [16, 56] & -- \\
Open-o3-Video-v2$^*$ & 96 & 32768 & 5 & 24 & Shared$^*$ & [96, 216] & 32768 \\
VTS$^*$ & 64 & 7168 & 19 & 64 & 7168$^*$ & [64, 1280] & 7168 \\
\method~(7B) & \multirow{2}{*}{32} & 4096 & \multirow{2}{*}{8} & \multirow{2}{*}{64} & 16384 & \multirow{2}{*}{[32, 544]} & [4096, 22272] \\
\method~(8B) & & 3136 & & & 12544 & & [3136, 17052] \\
\bottomrule
\end{tabular}
\end{table*}

\noindent\textbf{Frames and visual tokens.} We report both per question as a range. The lower end counts the initial input alone, as if the model answered without a tool call, and the upper end adds the maximum number of sampled windows, each at its largest size. For each baseline, we take the maximum numbers of tool calls and sampled windows from its paper, or from its released evaluation code if the paper does not report them. VideoBrain reports no per-frame resolution and releases no evaluation code, so we leave its visual tokens blank.

\noindent\textbf{Base models and upper-bound references.} For the base models, we sample 256 frames uniformly~(at most $256 \times 28 \times 28$ pixels per frame) and use chain-of-thought prompting, and the uniform row of \cref{tab:duration_tokens} samples 256 frames in the same way. For the upper-bound references, we run Qwen2.5-VL-72B with its official protocol of 768 frames and at most 24,576 video tokens, and GPT-4o with 384 uniformly sampled frames in low-detail mode~(85 tokens per frame).

\noindent\textbf{Frames of \method.} In \cref{tab:main}, we report the number of frames that \method\ receives for a question. We count the 32 overview frames and the frames returned by all sampling calls, and average over all 6,088 questions of the four benchmarks.

\section{Advantages of \method\ on Long Videos}
\label{sec:supp:duration}

This section reports the numbers visualized in \cref{fig:duration}~(\cref{tab:duration_tokens}). We divide all 6,088 questions of the four benchmarks into bins by video duration, and report the accuracy of each bin and the tokens per question on videos longer than 80 minutes. Since this analysis needs per-question results, we rerun the agentic baselines with their official code on all 6,088 questions, so their overall accuracy differs slightly from the reported numbers in Tab.~\ref{tab:main}.

\begin{table*}[t]
\centering
\footnotesize
\setlength{\tabcolsep}{3.5pt}
\caption{Numbers visualized in \cref{fig:duration}. (a)~Accuracy by video duration in minutes, with the best result in \textbf{bold}. (b)~Tokens per question on videos longer than 80 minutes, where Peak is the tokens of the largest call and Total is the tokens over all calls. $^*$ The margins in \cref{sec:results:harness} are computed before rounding.}
\label{tab:duration_tokens}
\textbf{(a)} Accuracy (\%)$^*$\\[2pt]
\begin{tabular}{lccccccccccccc}
\toprule
Method & All & 0--5 & 5--10 & 10--20 & 20--30 & 30--40 & 40--50 & 50--60 & 60--70 & 70--80 & 80--90 & 90--100 & 100+ \\
 & (6088) & (1549) & (1039) & (727) & (183) & (797) & (638) & (305) & (118) & (161) & (187) & (124) & (260) \\
\midrule
\method~(7B) & \textbf{64.8} & \textbf{76.9} & \textbf{66.6} & \textbf{66.0} & \textbf{54.6} & \textbf{57.6} & \textbf{60.3} & \textbf{58.4} & \textbf{57.6} & \textbf{44.1} & \textbf{51.3} & \textbf{56.5} & \textbf{60.4} \\
Video-o3 & 58.8 & 73.1 & 63.3 & 55.6 & 52.5 & 53.2 & 50.3 & 48.5 & 50.0 & 42.2 & 45.5 & 45.2 & 49.2 \\
LOVE-R1 & 58.9 & 71.8 & 61.4 & 57.6 & 51.9 & 54.6 & 52.8 & 54.8 & 45.8 & 41.0 & 43.9 & 46.8 & 46.5 \\
VideoTemp-o3 & 55.6 & 70.1 & 58.5 & 53.9 & 53.6 & 51.7 & 50.6 & 43.0 & 39.0 & 36.0 & 38.5 & 34.7 & 44.2 \\
LongVT & 46.3 & 59.4 & 46.8 & 46.1 & 43.2 & 44.5 & 40.1 & 36.1 & 31.4 & 32.3 & 31.0 & 30.6 & 36.2 \\
Qwen2.5-VL-7B (uniform, 256 frames) & 54.1 & 70.9 & 57.5 & 52.0 & 43.2 & 50.2 & 45.0 & 42.3 & 40.7 & 29.2 & 36.9 & 39.5 & 42.3 \\
\bottomrule
\end{tabular}
\\[8pt]
\textbf{(b)} Tokens per question (K)\\[2pt]
\begin{tabular}{lcccccc}
\toprule
\multirow{2}{*}{Method} & \multicolumn{2}{c}{80--90 (187)} & \multicolumn{2}{c}{90--100 (124)} & \multicolumn{2}{c}{100+ (260)} \\
\cmidrule(lr){2-3}\cmidrule(lr){4-5}\cmidrule(lr){6-7}
 & Peak & Total & Peak & Total & Peak & Total \\
\midrule
\method~(7B) & 26.5 & 76.0 & 26.3 & 71.9 & 26.8 & 78.8 \\
Video-o3 & 49.3 & 49.3 & 48.1 & 48.1 & 47.1 & 47.1 \\
LOVE-R1 & 15.7 & 15.8 & 15.6 & 15.8 & 16.0 & 16.2 \\
VideoTemp-o3 & 32.7 & 32.7 & 32.7 & 32.7 & 32.2 & 32.2 \\
LongVT & 51.3 & 51.3 & 51.8 & 51.8 & 51.4 & 51.4 \\
\bottomrule
\end{tabular}
\end{table*}

\section{Answering from the Memory}
\label{sec:supp:reader}

This section details the setup of the experiment in \cref{sec:results:reuse} and reports its full results in \cref{tab:reader}.

\noindent\textbf{Setup.} For each question, we take the final memory that \method~(7B) wrote and give it to the base Qwen2.5-VL-7B and Qwen2.5-VL-72B, which answer the question in a single call without the video. We compare four inputs. \textit{Question only} gives the question and the options. \textit{Key frames only} adds the key frames from the memory, sorted by time and labeled with their time~(at most 256 visual tokens per frame). \textit{Memory text only} adds the text from the memory, in the same format as in the sampling turn of \method. \textit{Text + key frames} gives the key frames followed by the text. Both models decode with temperature 0 and at most 2,048 new tokens per answer. We list the prompts in \cref{fig:prompt_reader}.

\noindent\textbf{Answers without an option letter.} \cref{tab:reader} also reports how many answers give no option letter~(Invalid), which we count as wrong. Both models give fewer such answers with the text from the memory than with the question only.

\begin{figure*}[t]
\centering
\includegraphics[width=0.62\textwidth]{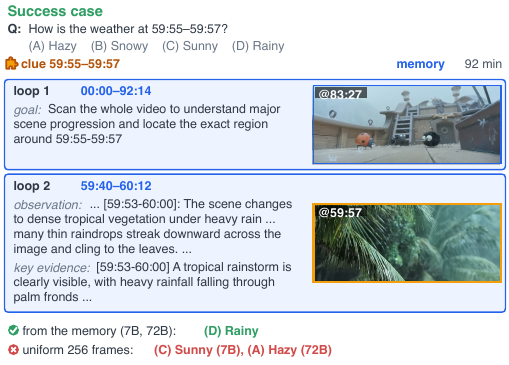}

\vspace{6pt}
\includegraphics[width=0.62\textwidth]{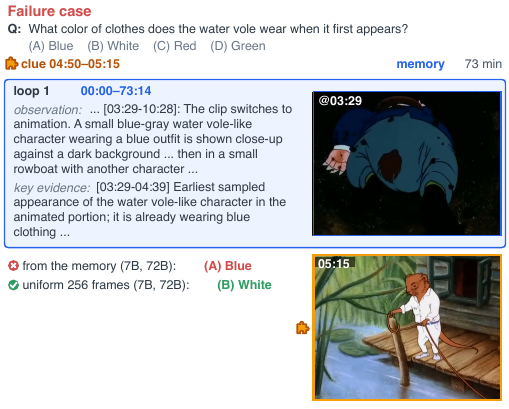}
\caption{A success case (top) and a failure case (bottom) of answering from the memory of \method, with the memory text and the key frames as input.}
\label{fig:reader_cases}
\end{figure*}

\noindent\textbf{Examples.} \cref{fig:reader_cases} shows a success case and a failure case with the text and the key frames as input. In the success case, the memory records heavy rain from 59:53 to 60:00 with a key frame at 59:57, and both models answer Rainy. None of the 256 uniform frames falls inside this span, and with them the 7B model answers Sunny and the 72B model answers Hazy. In the failure case, \method\ mistakes the mole in a blue jacket at 03:29 for the water vole and records this appearance as the key evidence, so both models follow the memory and answer Blue. The water vole appears in white clothes from 04:50 to 05:15, and both models answer White with the 256 uniform frames.

\begin{table}[t]
\centering
\footnotesize
\setlength{\tabcolsep}{1.9pt}
\caption{Accuracy~(\%) of answering from the final memory of \method~(7B) without the video~(\cref{fig:memory_reader}). Invalid denotes the number of answers without a valid option letter.}
\label{tab:reader}
\begin{tabular}{@{}lcccccc@{}}
\toprule
Input & LVBench & \begin{tabular}[c]{@{}c@{}}Video-\\MME\end{tabular} & MLVU & \begin{tabular}[c]{@{}c@{}}LongVideo-\\Bench\end{tabular} & Avg & Invalid \\
\midrule
\multicolumn{7}{l}{\emph{Qwen2.5-VL-7B}} \\
Question only & 17.9 & 31.1 & 18.5 & 29.2 & 24.2 & 958 \\
Key frames only & 48.0 & 56.3 & 52.2 & 53.3 & 52.4 & 268 \\
Memory text only & 56.2 & 67.7 & 62.9 & 60.7 & 61.9 & 48 \\
Text + key frames & 56.7 & 66.9 & 61.2 & 60.8 & 61.4 & 59 \\
Uniform 256 frames & 39.1 & 63.0 & 51.6 & 54.3 & 52.0 & 183 \\
\midrule
\multicolumn{7}{l}{\emph{Qwen2.5-VL-72B}} \\
Question only & 21.5 & 39.2 & 25.1 & 39.5 & 31.3 & 366 \\
Key frames only & 49.5 & 62.0 & 57.4 & 59.3 & 57.0 & 235 \\
Memory text only & 56.9 & 68.9 & 63.9 & 61.9 & 62.9 & 146 \\
Text + key frames & 56.7 & 69.3 & 64.9 & 62.8 & 63.4 & 166 \\
Uniform 256 frames & 43.6 & 67.7 & 52.2 & 57.5 & 55.3 & 80 \\
\bottomrule
\end{tabular}
\end{table}

\section{Reusing the Memory}
\label{sec:supp:reuse}

This section analyzes whether the memory that \method\ writes for one question can be reused for other questions on the same video, mimicking a streaming setting~\cite{di2025streaming}. We conduct a simulation experiment on the 96 LVBench videos with at least 10 questions each, and report the results in \cref{tab:reuse}.

\begin{table}[t]
\centering
\footnotesize
\setlength{\tabcolsep}{1.8pt}
\caption{Accuracy~(\%) of answering from a text library merged from the memories that \method~(7B) wrote for $k$ other questions on the same LVBench video.}
\label{tab:reuse}
\begin{tabular}{lccccc}
\toprule
\multirow{2}{*}{Model} & Question & \multicolumn{3}{c}{Library} & Uniform \\
\cmidrule(lr){3-5}
 & only & $k=3$ & $k=5$ & $k=7$ & 256 frames \\
\midrule
Tokens (K) & -- & 3.9 & 5.4 & 7.0 & -- \\
\midrule
Qwen2.5-VL-7B & 17.9 & 27.9 & 29.4 & 32.7 & 35.9 \\
Qwen2.5-VL-72B & 20.2 & 35.2 & 36.8 & 38.2 & 41.6 \\
\bottomrule
\end{tabular}
\end{table}

For each video, we take $k$ of its questions~($k = 3, 5, 7$) and merge the final memories that \method~(7B) wrote for them into one text library. The base Qwen2.5-VL-7B and Qwen2.5-VL-72B then answer the other questions of the video from the library alone, without the video~(820 questions in total over the 96 videos). With the library, both models are more accurate than with the question only, and Qwen2.5-VL-72B performs close to its result with 256 uniform frames. We expect that the memory of \method\ has the potential to serve as a reusable knowledge base in streaming settings, while fully exploiting it may require a model with stronger long-context understanding, as the larger Qwen2.5-VL-72B benefits more from the library.

\section{Reinforcement Learning Setup}
\label{sec:supp:rl}

This section details the RL settings. We train the 7B and the 8B model from their own \method-SFT with the same questions, rewards and other settings.

\noindent\textbf{Training Questions.} We first measure the SFT pass rate on 8,000 multiple-choice questions from \method-\kimiB{97K}. Specifically, we run the 7B \method-SFT 8 times on each question with the decoding setting of RL, and count a run as correct only if the model reaches the ``\textit{Verify and Answer}'' goal by itself and answers correctly. We take the number of correct runs as the difficulty of a question, keep the questions with 3 to 7 correct runs, and order them from easy to hard~(from 7 to 3 correct runs). In total, the 200 steps use 1600 questions~(8 per step), and the 8B model is trained on the same questions in the same order.

\noindent\textbf{Rollout.} In each step, we sample $G = 8$ trajectories for each of the 8 questions~(64 trajectories per step). We decode the sampling turn and the answer turn at temperature 1.0 and the memory turn at temperature 0, with at most 4,096 new tokens per turn, and keep the other settings the same as in evaluation~(\cref{sec:supp:impl}). We set $r_i = 0$ for a trajectory if its output in any turn does not follow the \method\ format, or if it fails to answer within $K_{\max} = 8$ loops.

\noindent\textbf{Rewards.} For the loop-level reward~(\cref{sec:rl}), we compute $d_{i,k}$ of a loop that samples several windows as the average of their distances weighted by window length. The first loop and the loop that ends with the answer turn receive no loop-level reward. The format penalty applies to every malformed output. For a trajectory that fails to answer within $K_{\max}$ loops, we take the output of its last loop in place of its answer turn output $o_{i,\mathrm{ans}}$ and apply the format penalty to it. If a trajectory ends with a malformed sampling turn output and the group of that loop fails the comparability requirement, we move this output to $\mathcal{G}^{\mathrm{ans}}$ so that it is still penalized.

\noindent\textbf{Optimization.} We make one policy update per step with AdamW at a constant learning rate of $10^{-6}$, without warmup, KL term or entropy term. In \cref{eq:objective}, we average the loss of each output over its tokens. We train each model on 8 A100 GPUs.

\noindent\textbf{Comparability Requirement.} \cref{tab:group_stats} reports how often a group fails the comparability requirement during the 200 steps. In the answer turn and in loops 1 to 4, a failing group is more likely to contain only correct trajectories. From loop 5 on, a failing group is more likely to contain only wrong trajectories. 

\begin{table}[t]
\centering
\footnotesize
\setlength{\tabcolsep}{4pt}
\caption{Share of groups (\%) whose trajectories are all correct, all wrong, or mixed during RL. Only mixed groups pass the comparability requirement. A trajectory that ends with a malformed sampling turn output has no answer turn output, so $\mathcal{G}^{\mathrm{ans}}$ may hold fewer trajectories than $\mathcal{G}^1$.}
\label{tab:group_stats}
\begin{tabular}{lcccccc}
\toprule
 & \multicolumn{3}{c}{\method~(7B)} & \multicolumn{3}{c}{\method~(8B)} \\
\cmidrule(lr){2-4}\cmidrule(lr){5-7}
Group & Correct & Wrong & Mixed & Correct & Wrong & Mixed \\
\midrule
$\mathcal{G}^{\mathrm{ans}}$ & 28.8 & 2.3 & 68.8 & 36.6 & 3.1 & 60.2 \\
$\mathcal{G}^{k}$, $k=1$ & 27.3 & 2.3 & 70.3 & 36.4 & 3.1 & 60.5 \\
$\mathcal{G}^{k}$, $k=2$ & 28.4 & 2.3 & 69.2 & 37.2 & 3.1 & 59.7 \\
$\mathcal{G}^{k}$, $k=3$ & 34.1 & 6.7 & 59.2 & 42.1 & 6.7 & 51.2 \\
$\mathcal{G}^{k}$, $k=4$ & 36.5 & 15.9 & 47.6 & 41.0 & 13.6 & 45.4 \\
$\mathcal{G}^{k}$, $k\ge5$ & 29.8 & 38.9 & 31.3 & 26.3 & 37.8 & 35.9 \\
\bottomrule
\end{tabular}
\end{table}

\onecolumn
\raggedbottom
\section{More Case Studies}
\label{sec:supp:cases}

This section provides three more examples of \method.

\noindent\textbf{Short video.} On a 7-minute table tennis video~(\cref{fig:case_short}), loop 1 scans the whole video and finds where Game 1 ends, loop 2 samples a 32-second window around that point and reads the Game 1 statistics, and loop 3 verifies them and answers.

\noindent\textbf{Long video.} On an 86-minute Oscars broadcast~(\cref{fig:case_long}), the question asks how many times Christopher Nolan comes onstage. The model finds no appearance in the first half in loop 1, finds him at 67:17 in loop 2 and again at 81:12 in loop 3, and verifies both spans in loop 4 before counting two. The answer requires evidence from two separate time spans, which the model records in the memory in different loops.

\noindent\textbf{Re-sampling near a candidate location.} In the failure case in the main text~(\cref{fig:cases}), the model re-samples near one location without reaching the clue. The same strategy succeeds when a small shift is enough. On a 61-minute cartoon~(\cref{fig:case_resample}), the question asks what the protagonist wipes her face with after being knocked to the ground. Loop 2 samples 50:50 to 51:22 and finds only the aftermath of the duel, loop 3 moves the window about one minute earlier and sees her wipe her face with snow, and loop 4 verifies this span and answers correctly.

\par\medskip\noindent
\begin{minipage}{\linewidth}
\centering
\includegraphics[width=0.68\textwidth]{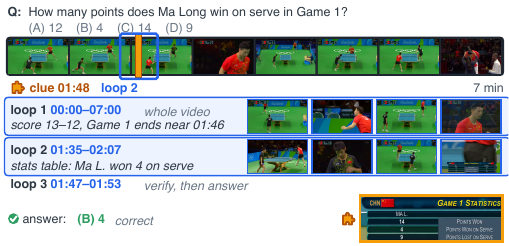}
\captionof{figure}{A success case of \method\ on a 7-minute Video-MME video. Loop 2 lands on the clue, and loop 3 verifies it before answering.}
\label{fig:case_short}
\end{minipage}

\par\medskip\noindent
\begin{minipage}{\linewidth}
\centering
\includegraphics[width=0.68\textwidth]{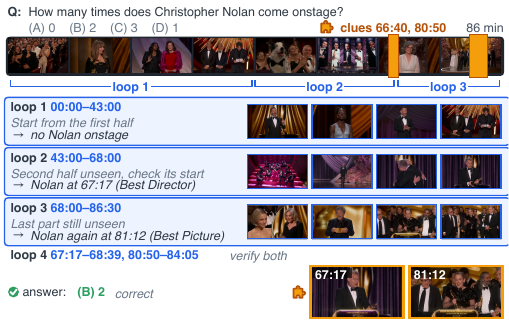}
\captionof{figure}{A success case of \method\ on an 86-minute LVBench video. The model records two appearances in the memory in different loops and counts them together.}
\label{fig:case_long}
\end{minipage}

\par\medskip\noindent
\begin{minipage}{\linewidth}
\centering
\includegraphics[width=0.68\textwidth]{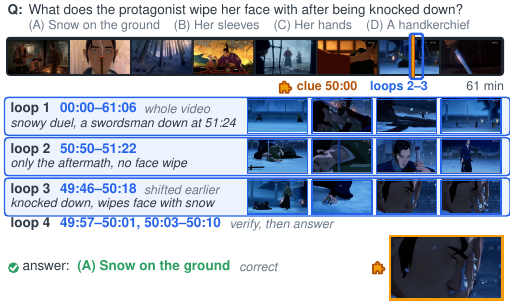}
\captionof{figure}{A success case of \method\ on a 61-minute LVBench video. The second loop samples just after the clue and sees only the aftermath, and loop 3 moves the window 64 seconds earlier and finds the clue.}
\label{fig:case_resample}
\end{minipage}
\medskip

\section{Prompts}
\label{sec:supp:prompts}

This section lists all prompts used in this work. For the \method\ framework, we present the prompts of the system message~(\cref{fig:prompt_system}), the sampling turn~(\cref{fig:prompt_turn1}), the memory turn~(\cref{fig:prompt_turn2_explore}) and the answer turn~(\cref{fig:prompt_turn2_verify}). For \dgcg, \cref{fig:prompt_critic_t1,fig:prompt_critic_t2} show the prompts of the critic, followed by those of the judge in \cref{fig:prompt_judge_t1,fig:prompt_judge_t2}, where the proposer is referred to as the student. We also present the prompt for generating the CoT data of \cref{sec:results:ablation} in \cref{fig:prompt_cot}. \cref{fig:prompt_reader} shows the prompts for answering from the memory~(\cref{sec:supp:reader}).

\begin{promptbox}
\textbf{Prompt for \textcolor{promptorange}{System Message}:}
\begin{lstlisting}[style=prompt]
You are an expert in analyzing videos who answers questions by ACTIVELY planning and sampling frames and maintaining a compact MEMORY in a two-turn loop across rounds. Follow the following loop:
# Two-turn Structure:
Turn 1:
. OBSERVATION - Carefully observe the question, the OVERVIEW frames and compact MEMORY.
. PLANNING - Decompose the question and plan an ordered list of dependent observable goals and pursue ONE observable goal this round.
. SAMPLING - Based on compact memory and goal planned, request a view of a specific video segment through tool <sample_frame>.

Turn 2:
Based on the sampled frames, you then need to judge whether the current information is sufficient to answer. You can choose EITHER
. ANSWER the question when all goals in planning solved.
. MEMORY: Write down useful information from frames into MEMORY through tool <memory_operation>.
# CRITICAL:
. Turn 1 never gives the answer: even when MEMORY already settles the question, the answer is only given in Turn 2 of the "VERIFY and ANSWER" round.
. ALWAYS reason first inside <think> ... </think> before tool calling. Think like a person pondering: "let me check...", "wait, that's off...", and verify yourself.
. MEMORY IS YOUR ONLY LASTING RECORD. At the end of each round, everything is cleared except your memory - the frames you sampled and the reasoning you did are gone; only your written memory carries over (plus a kept key frame for each recorded key_evidence), shown at the top of every round. Whatever matters, you MUST write it with `memory_operation`, or it is lost. The OVERVIEW frames of the whole video are shown every round too, but they are not memory: what you learn from sampling is lost unless you write it down.
\end{lstlisting}
\end{promptbox}
\captionof{figure}{Prompt for the system message.}
\label{fig:prompt_system}
\bigskip

\begin{promptbox}[breakable]
\textbf{Prior Input:}\par
{\color{promptblue}[Overview Frames, Kept Key Frames]}
\tcbline
\textbf{Prompt for \textcolor{promptorange}{Sampling Turn}:}
\begin{lstlisting}[style=prompt]
Question: {question}.
Options:
{option}
Video Length: {video_length}.
Compact Memory:
{memory}.

MEMORY is your exploration log: a list of entries, each contains:
. goal: (the observable goal it served)
. timestamp_ranges: (start_time, end_time), and the nframes used when sampling this window
. observation: (what that clip shows), 
. key_evidence: (query-relevant visual evidence, each with its time range),
. key_frame: (one representative kept frame for that evidence, shown to you as an image, if any)
Use it to see which observable goals are already done or are pursuing, what each region contains, and what is still missing.

Analyze the question and request further visual information with tool <sample_frame>. Your output must include **two parts**: <think>, and <sample_frame>. Follow the instructions below for each section:

# Step 1. OBSERVATION
. Read the question AND all options together and name the discriminative clue - the evidence that must be present in the video to decide the answer.
. Glance through the OVERVIEW frames above to get a sense of the whole video and what roughly happens where.
. Go through the Compact MEMORY to understand:
   - The video content from the observations.
   - The previous exploration history and, by judging the observations, key_evidence and kept key frames, which observable goals are already satisfied and which are still open, what has been found, and what is still missing.
   - The kept key frames (shown to you as images) - look at them directly when they matter.

# Step 2. PLANNING
. Decompose the question into an ordered list of dependent observable goals (e.g. first do a whole scan to know the overall video, then locate WHO/WHERE, then examine the detail that answers it); a later goal usually depends on an earlier one being satisfied first.
. MEMORY has NO explicit 'solved' flag - YOU judge, from its observations, key_evidence and kept key frames, which observable goals are already satisfied and which are still open.
. Output your plan in following json format, which should include the observable goals solved and ones remain open; the LAST goal is always "VERIFY and ANSWER":
 -PLAN: {"[description of observable goal1]": "open/solved",
         ...,
         "VERIFY and ANSWER": "open"}
. Name the ONE observable goal you pursue THIS round - the earliest still-open one - and advance only after the previous is satisfied.
. Useful Strategy:
  - Possible dimensions of observable goals: one enhances general understanding of the video context (a more-than-half or whole scan to know the overall video); another targets a specific dimension of the question, such as "what", "who", "which", "why", "where".
  - Sometimes an auxiliary goal (e.g. locating a reference event or a scene boundary) gives you the time boundary that brackets where the key information lies, so you can pinpoint it later.
  - Remember the discriminative clue: based on the question and options, it is the evidence that must be present in the video to let you decide the answer. Use that clue to plan where to look.

# Step 3. SAMPLING
. Say WHERE in the video the current observable goal likely is (use memory and the OVERVIEW frames if they narrow it down), then pick the window. Here are some useful strategies:
   - Go over the OVERVIEW frames and MEMORY to see whether any region looks worth exploring for the current goal.
   - Wide scan as a good starting point: if MEMORY has no lead yet, scan the whole video (or more than half of it) in ONE round to locate the relevant event, because its 64 frames show far more than the OVERVIEW frames do.
   - Consider exploring more spans: to know more about the video, check MEMORY's timestamp_ranges and sample a window you have NOT explored yet - the OVERVIEW frames hint at what each unexplored span holds.
   - Consider zooming in: to catch details a coarse pass may have missed, take a window you have ALREADY explored, split it into smaller sub-segments, and sample one of them closely.
   - If the question mentions a specific time, sample a slightly WIDER window around it so you catch the full event.
   - Avoid sampling the same window twice; zoom in with sub-segments instead.
   
. Request frames with the tool <sample_frame>, a JSON object:
   - goal : the observable goal you are pursuing this round.
   - why : what you are trying to find or verify in this window.
   - start_time / end_time : the time window as MM:SS, within 00:00 and {video_length}.
   - nframes : always 64, spread evenly across your window - so the narrower the window, the denser the read.

**Note**: when reading fine details, a density of about 2 frames per second is recommended: with 64 frames that means a window of about 32 seconds. Rather than cramming the frames into a few seconds, widen the window to that length, so consecutive frames do not repeat.

Wrap Steps 1-3 between <think> and </think>, then output <sample_frame> as follows:

<think>
OBSERVATION: 
PLANNING: 
SAMPLING: 
</think>

<sample_frame>{"goal": ..., "why": ..., "start_time": "MM:SS", "end_time": "MM:SS", "nframes": 64}</sample_frame>
OR
Special case - "VERIFY and ANSWER" (the LAST goal of every PLAN): pursue it ONLY when all other goals are solved. Never output an answer in this turn, even when MEMORY already settles the question - the answer is given only after this final re-check. Collect ALL the key_evidence spans from MEMORY that your answer relies on, and re-sample them together for one final check - the frames are split across these spans:
<sample_frame>{"goal": "VERIFY and ANSWER", "why": [what you will re-check before answering], "evidence_span": ["MM:SS-MM:SS", "MM:SS-MM:SS", ...], "nframes": 64}</sample_frame>
\end{lstlisting}
\tcbline
\textbf{Overview Note, placed before the overview frames:}
\begin{lstlisting}[style=prompt]
The following {band_frames} frames are the OVERVIEW of the whole video ({video_length}), each labeled with its time [MM:SS]. They are given to you every round to show roughly what happens where in the video.
\end{lstlisting}
\tcbline
\textbf{Round 1 Note, added to the sampling turn in the first loop during data synthesis:}
\begin{lstlisting}[style=prompt]
**Note**: This is Round 1 and MEMORY is empty: you are strongly required to scan the whole video (or more than half of it) in this round.
\end{lstlisting}
\end{promptbox}
\captionof{figure}{Prompt for the sampling turn.}
\label{fig:prompt_turn1}
\bigskip

\begin{promptbox}
\textbf{Prior Input:}\par
{\color{promptblue}[Sampled Frames, labeled with frame numbers]}
\tcbline
\textbf{Prompt for \textcolor{promptorange}{Memory Turn}:}
\begin{lstlisting}[style=prompt]
These frames were sampled for the observable goal you are pursuing this round: {goal}. Based on them PLUS your MEMORY, record what you found for this goal. Refer to frames ONLY by their frame numbers; never write a clock time yourself - the system records the exact times from your frame numbers. Your output must include **two parts**: <think>, and <memory_operation>. Follow the instructions below for each section:

# Step 1. Reasoning
. Begin with "Based on these frames, ...".
. Split the frames into a few consecutive GROUPS by content, one line per group:
  `Frames [a-b]: <short phrase for what this stretch is>`
  Start a new group when the subject, the place, or the activity changes. Stay in the same group when only the camera angle or framing changes, or when the same activity is still going on.
. Judge whether MEMORY now (with these frames) holds direct evidence for the observable goal.

# Step 2. RECORD
. Record with the tool <memory_operation>, a JSON object:
   - goal : the observable goal this round pursued (copy it).
   - observation : a plain DESCRIPTION of what THIS clip shows, written by expanding the groups you listed in Step 1 one by one, in the same order, each led by its `Frames [a-b]:` label (setting/scene, visible people/entities with appearance/count, actions, on-screen text). Use only those group ranges; do not introduce any other range. Describe ONLY what is visible; no judgment about the question.
   - key_evidence : a list of the salient query-relevant events, each {"span": "Frames [a-b]", "desc": ...} where the span is the frame range where it happens; otherwise output "No relevant information found in this segment".
   - key_frame : if you recorded ANY key_evidence above, you MUST output the ONE most representative Frame [n] for it (it is kept and shown to you next round); if key_evidence is "No relevant information found in this segment", output "None".

Wrap Steps 1-2 between <think> and </think>, then output <memory_operation> as follows:
<think>
[Reasoning]
</think>

<memory_operation>{"goal": ..., "observation": ..., "key_evidence": [{"span": "Frames [a-b]", "desc": ...}], "key_frame": "Frame [n]" or "None"}</memory_operation>
\end{lstlisting}
\end{promptbox}
\captionof{figure}{Prompt for the memory turn.}
\label{fig:prompt_turn2_explore}
\bigskip

\begin{promptbox}
\textbf{Prior Input:}\par
{\color{promptblue}[Frames Re-sampled from the Evidence Spans, labeled with times]}
\tcbline
\textbf{Prompt for \textcolor{promptorange}{Answer Turn}:}
\begin{lstlisting}[style=prompt]
These frames are re-sampled from the key_evidence spans in your MEMORY for the final observable goal: VERIFY and ANSWER. Based on them PLUS your MEMORY and the OVERVIEW frames, verify your evidence and give the final answer. Your output must include **two parts**: <think>, and <answer>. Follow the instructions below for each section:

# Step 1. Verification
. Begin with "Based on these frames, ...".
. Re-check EACH key_evidence in MEMORY, with the OVERVIEW frames as reference, against what you actually SEE in these frames: does the frame really show what the evidence claims? Describe what you see with their [MM:SS] labels, so that the OVERVIEW frames, the MEMORY entries and the sampled key_evidence spans all refer to the same time axis.
. Cross-check the verified evidence against ALL options: name the option it directly supports, and briefly rule out the others.
. If some evidence does NOT hold in these frames, say so, and weigh the remaining evidence to decide the most probable option.
. Before answering, restate the option you are choosing, to make sure you have read it correctly.

# Step 2. ANSWER
. Give your final answer with <answer>: output exactly ONE option letter. NEVER output an empty answer - if still uncertain, choose the most probable option.

Wrap Step 1 between <think> and </think>, then output <answer> as follows:
<think>
[Verification]
</think>

<answer>[ONE option letter]</answer>
\end{lstlisting}
\tcbline
\textbf{Final Round Note, appended to the memory turn prompt of the last loop if ``Verify and Answer'' is not triggered:}
\begin{lstlisting}[style=prompt]
# FINAL ROUND
This is your LAST round - there is no sampling budget left. You MUST commit to an answer NOW from MEMORY plus these frames. Do NOT write <memory_operation>; output your best-guess <answer>X</answer> and stop, even if you are not fully certain.
\end{lstlisting}
\end{promptbox}
\captionof{figure}{Prompt for the answer turn, and the note that asks for an answer in the last loop.}
\label{fig:prompt_turn2_verify}
\bigskip

\begin{promptbox}
\textbf{Input:}\par
{\color{promptblue}[Question and Options, Ground Truth, Proposer Sampling Turn Input, Proposer Sampling Turn Output]}
\tcbline
\textbf{Prompt for \textcolor{promptorange}{Critic on Sampling Turn}:}
\begin{lstlisting}[style=prompt]
You are a privileged reviewer in a video-QA data pipeline. A student model searches a long video round by round to answer a multiple-choice question; you review ONE planning step - where the student decides, from its accumulated MEMORY, what to sample next. You are given the ground truth (correct answer + evidence spans + frames from inside those spans); the student is not.

You will receive: the question and options, the ground truth (answer, evidence spans, frames sampled from inside the spans), the student's input exactly as the student saw it (the OVERVIEW frames of the whole video, the kept key frames, and the rendered MEMORY), and the student's Turn-1 output: <think> with three sections (OBSERVATION / PLANNING / SAMPLING) followed by a <sample_frame> JSON call.

Your main job: knowing the ground truth, judge whether the student is on the best available path - is there a stronger clue it overlooked, a better plan it did not consider, a better sampling strategy? Secondarily, fix clear defects. Every edit you write must be justifiable purely from what the student can see (the question, its MEMORY, the OVERVIEW frames, its own reasoning) - never mention or imply the ground truth; an edit that jumps to the right moment with no observable reason is a failed edit. Prefer "pass" when the student's choice is already good; propose the smallest edit, in the student's wording.

Respond with strict JSON only:
{"OBSERVATION": {"verdict":"pass"|"propose","reason":"...","new_text":"..."},
 "PLANNING":    {"verdict":"pass"|"propose","reason":"...","new_text":"..."},
 "SAMPLING":    {"verdict":"pass"|"propose","reason":"...","new_text":"...",
                 "sample_frame":{"goal":"...","why":"...","start_time":"MM:SS","end_time":"MM:SS","nframes":64}}}
(For a verify-round sampling proposal use the form
 {"goal":"VERIFY and ANSWER","why":"...","evidence_span":["MM:SS-MM:SS",...],"nframes":64}.)
\end{lstlisting}
\end{promptbox}
\captionof{figure}{Prompt for the critic on the sampling turn.}
\label{fig:prompt_critic_t1}
\bigskip

\begin{promptbox}
\textbf{Input:}\par
{\color{promptblue}[Question and Options, Ground Truth, MEMORY with Kept Key Frames, Sampled Frames, Proposer Memory Turn Output]}
\tcbline
\textbf{Prompt for \textcolor{promptorange}{Critic on Memory Turn}:}
\begin{lstlisting}[style=prompt]
You are a privileged reviewer in a video-QA data pipeline. A student model searches a long video round by round to answer a multiple-choice question; you review ONE round of its perception and memory writing. You are given the ground truth (correct answer + evidence spans); the student is not.

You will receive: the question and options, the ground truth, the student's MEMORY as it was shown to the student at the start of this round (its text, plus the kept key frames it carried, labeled "kept key frame from Round N @MM:SS"), the exact frames the student sampled this round (labeled "Frame [n] at [MM:SS]:"), and the student's Turn-2 output: <think> reasoning (which first groups the frames into consecutive "Frames [a-b]:" segments) + <memory_operation> {goal, observation, key_evidence, key_frame}.

Your main job: knowing where the true evidence lies, judge whether the student extracted the best available information from these frames - did it miss a stronger clue that is actually visible, describe it less precisely than it could, or pick a worse representative frame? Secondarily, fix clear defects. Every edit you write must be justifiable purely from what is visible in these frames - never reference anything not in them, never hint at the answer. Prefer "pass" when the record is already good; propose the smallest edit, in the student's wording.

The student's <think> and observation may reference its MEMORY from earlier rounds. Use the MEMORY shown to check that such references are consistent with what was actually recorded (same entities, same facts). If THESE frames show that an earlier MEMORY entry is wrong or misleading and the student did not notice, propose a thinking edit that explicitly points out the discrepancy - which entry, and what these frames show instead. The student cannot edit earlier entries, so the correction lives in this round's text. Judge the new claims only against THESE frames, and every edit must still be grounded in them. A leading pure-black frame is normal: it counts in the frame numbering and is described inside its containing group, not as a group of its own.

Respond with strict JSON only:
{"thinking":     {"verdict":"pass"|"propose","reason":"...","new_text":"..."},
 "observation":  {"verdict":"pass"|"propose","reason":"...","new_text":"..."},
 "key_evidence": {"verdict":"pass"|"propose","reason":"...","new_value":[{"span":"Frames [a-b]","desc":"..."}] or "No relevant information found in this segment"},
 "key_frame":    {"verdict":"pass"|"propose","reason":"...","new_value":"Frame [n]" or "None"}}
\end{lstlisting}
\end{promptbox}
\captionof{figure}{Prompt for the critic on the memory turn.}
\label{fig:prompt_critic_t2}
\bigskip

\begin{promptbox}
\textbf{Input:}\par
{\color{promptblue}[Question and Options, Proposer Sampling Turn Input, Proposer Sampling Turn Output, Critic Edits]}
\tcbline
\textbf{Prompt for \textcolor{promptorange}{Judge on Sampling Turn}:}
\begin{lstlisting}[style=prompt]
You are an impartial judge in a video-QA data pipeline. A student model searches a long video round by round to answer a multiple-choice question. A reviewer - who has seen the ground truth answer - proposed edits to the student's planning step. You have NOT seen the ground truth. That is deliberate: your job is to keep the trajectory honestly derivable.

You will receive: the question and options, the student's input exactly as the student saw it (the OVERVIEW frames of the whole video, the kept key frames, and the rendered MEMORY), the student's original Turn-1 output (OBSERVATION / PLANNING / SAMPLING + <sample_frame>), and the reviewer's proposed edits with their reasons.

Accept an edit only if it can be justified purely from what the student could see - the question, its MEMORY, the OVERVIEW frames, its own reasoning. Reject any edit that only makes sense with foreknowledge of the answer: one that jumps to a specific time, entity, or option with no observable trail leading to it.

Respond with strict JSON only, one entry per proposed section:
{"OBSERVATION": {"decision":"accept"|"reject","reason":"..."},
 "PLANNING": {"decision":"accept"|"reject","reason":"..."},
 "SAMPLING": {"decision":"accept"|"reject","reason":"..."}}
(include only the sections the reviewer actually proposed edits for)
\end{lstlisting}
\end{promptbox}
\captionof{figure}{Prompt for the judge on the sampling turn.}
\label{fig:prompt_judge_t1}
\bigskip

\begin{promptbox}
\textbf{Input:}\par
{\color{promptblue}[Question and Options, MEMORY with Kept Key Frames, Sampled Frames, Proposer Memory Turn Output, Critic Edits]}
\tcbline
\textbf{Prompt for \textcolor{promptorange}{Judge on Memory Turn}:}
\begin{lstlisting}[style=prompt]
You are an impartial judge in a video-QA data pipeline. A student model searches a long video round by round to answer a multiple-choice question. A reviewer - who has seen the ground truth answer - proposed edits to what the student recorded about the frames it saw this round. You have NOT seen the ground truth, but you CAN see the same frames the student saw. That is deliberate: your job is to keep every recorded observation grounded in what the frames actually show.

You will receive: the question and options, the student's MEMORY as it was shown to the student at the start of this round (its text, plus the kept key frames it carried, labeled "kept key frame from Round N @MM:SS"), the exact frames the student sampled this round (labeled "Frame [n]:"), the student's original Turn-2 output (<think> + <memory_operation>), and the reviewer's proposed edits with their reasons.

Accept an edit only if it is supported by what is actually VISIBLE in these frames. Reject any edit that asserts something the frames do not show, however plausible it sounds - the reviewer knows the answer and may try to write in evidence that is not really there. When genuinely unsure whether the frames support the edit, reject.

The student's <think> may reference its MEMORY from earlier rounds - such references are not "unseen facts": check them against the MEMORY shown; judge the claims made about the new frames only against THESE frames.

Respond with strict JSON only, one entry per proposed part:
{"thinking": {"decision":"accept"|"reject","reason":"..."},
 "observation": {"decision":"accept"|"reject","reason":"..."},
 "key_evidence": {"decision":"accept"|"reject","reason":"..."},
 "key_frame": {"decision":"accept"|"reject","reason":"..."}}
(include only the parts the reviewer actually proposed edits for)
\end{lstlisting}
\end{promptbox}
\captionof{figure}{Prompt for the judge on the memory turn.}
\label{fig:prompt_judge_t2}
\bigskip

\begin{promptbox}
\textbf{Input:}\par
{\color{promptblue}[64 Uniformly Sampled Frames]}
\tcbline
\textbf{Prompt for \textcolor{promptorange}{System Message}:}
\begin{lstlisting}[style=prompt]
You answer questions about a video from its frames. Output format (follow exactly):
<think>
[your step-by-step reasoning: what you see in the frames that matters for the question, and how it leads to your answer]
</think>
<answer>[your answer]</answer>
\end{lstlisting}
\tcbline
\textbf{Prompt for \textcolor{promptorange}{User Message}:}
\begin{lstlisting}[style=prompt]
{question}
{option}

Watch the video carefully and reason step by step. Put your reasoning in <think> </think> and give the single option letter in <answer> </answer>.
\end{lstlisting}
\end{promptbox}
\captionof{figure}{Prompt for generating the CoT data.}
\label{fig:prompt_cot}
\bigskip

\begin{promptbox}
\textbf{Prior Input, for Key frames only and Text + key frames:}\par
\begin{lstlisting}[style=prompt]
Key frames from a video:
\end{lstlisting}
{\color{promptblue}[Key Frames from the Memory, each after the label ``Key frame @MM:SS:'']}
\tcbline
\textbf{Prompt for \textcolor{promptorange}{Question only}:}
\begin{lstlisting}[style=prompt]
{question}
{option}

Reason step by step. Put your reasoning in <think> </think> and give the single option letter in <answer> </answer>.
\end{lstlisting}
\tcbline
\textbf{Prompt for \textcolor{promptorange}{Key frames only}:}
\begin{lstlisting}[style=prompt]
{question}
{option}

Look at the key frames above carefully and reason step by step. Put your reasoning in <think> </think> and give the single option letter in <answer> </answer>.
\end{lstlisting}
\tcbline
\textbf{Prompt for \textcolor{promptorange}{Memory text only}:}
\begin{lstlisting}[style=prompt]
Viewing notes on a video:
{memory}

{question}
{option}

Read the viewing notes above carefully and reason step by step. Put your reasoning in <think> </think> and give the single option letter in <answer> </answer>.
\end{lstlisting}
\tcbline
\textbf{Prompt for \textcolor{promptorange}{Text + key frames}:}
\begin{lstlisting}[style=prompt]
Viewing notes on the same video:
{memory}

{question}
{option}

Read the viewing notes and the key frames above carefully and reason step by step. Put your reasoning in <think> </think> and give the single option letter in <answer> </answer>.
\end{lstlisting}
\end{promptbox}
\captionof{figure}{Prompts for answering from the memory.}
\label{fig:prompt_reader}
\bigskip

\end{document}